\documentclass[11pt,a4paper]{article}
\usepackage[margin=28mm]{geometry}
\usepackage[T1]{fontenc}
\usepackage[utf8]{inputenc}

\usepackage{amsmath,amsthm,newtxtext,newtxmath}
\usepackage{microtype,booktabs,xcolor,tikz}
\usepackage[font=small,labelfont=bf]{caption}
\usepackage{needspace}
\usepackage[unicode,bookmarksnumbered,hidelinks]{hyperref}
\hypersetup{pdftitle={Why JEPA and LeJEPA Can Fail at Every Global Optimum},
 pdfsubject={A Mathematical Impossibility Result for Predictive Representation Learning},
 pdfauthor={Tianhao Chen},
 pdfkeywords={joint embedding predictive architectures, self-supervised learning, predictive sufficiency}}
\definecolor{teal}{HTML}{006B68}
\definecolor{rust}{HTML}{AC4323}
\definecolor{axis}{HTML}{88929A}
\definecolor{mist}{HTML}{EAF0F0}
\newcommand{\E}{\mathbb E}
\newcommand{\R}{\mathbb R}
\newcommand{\N}{\mathcal N}
\newcommand{\Law}{\mathcal L}

\newcommand{\Var}{\operatorname{Var}}
\newcommand{\Acc}{\operatorname{Acc}}

\newcommand{\ii}{\mathrm i}
\newcommand{\one}{\mathbf 1}
\newcommand{\arx}[1]{\href{https://arxiv.org/abs/#1}{arXiv #1}}
\newtheorem{theorem}{Theorem}
\newtheorem{lemma}{Lemma}
\newtheorem{proposition}{Proposition}
\newtheorem{corollary}{Corollary}
\theoremstyle{definition}

\theoremstyle{remark}
\newtheorem{remark}{Remark}
\newcommand{\prooflink}[1]{\hyperref[#1]{Appendix~\ref*{#1}}}

\title{\bfseries Why JEPA and LeJEPA Can Fail\\at Every Global Optimum\\[5pt]
 \large\mdseries A Mathematical Impossibility Result for Predictive Representation Learning}
\author{Tianhao Chen\\[3pt]
 \normalsize PearsEVO\\
 \small\href{mailto:52205500028@stu.ecnu.edu.cn}{\texttt{52205500028@stu.ecnu.edu.cn}}}
\date{}
\begin{document}
\maketitle
\begin{center}\small Extended edition with analytic supplements\end{center}
\begin{abstract}
Does predicting a learned representation preserve the information needed to predict the next observation? We construct a stationary process and a fixed task on which the input permits 99\% accuracy, while every globally optimal code permits only 1\%. The two objectives are white scalar self-prediction with an unrestricted predictor and two-view LeJEPA with the expected per-view SIGReg penalty at a fixed batch size. Both attain their minima and exclude constant optima. At any sufficiently small positive excess, identical loss values permit 990,001 distinct accuracies, including both extremes. We quantify the effect of readout noise, derive sharp risk bounds for Lipschitz decoders, and give conditions under which a fixed future target prevents any merging of finite states. Two further examples isolate mechanisms in LeWorldModel and SADL. An action-conditioned loss can select a code useless for control. An active supply penalty can transmit only the background at every optimum. Lean~4 verifies these finite counterexamples, the interior accuracy grid and the risk endpoints.
\end{abstract}

\section{Introduction}\label{sec:intro}
Imagine observing a scene with two independently changing attributes. One is the background. The other determines a label we want to predict at the next time step. Both are highly predictable. If the background persists slightly longer, which attribute will a self-predictive representation preserve?

A joint embedding predictive architecture (JEPA) can learn both what to predict and how to predict it. When the target is itself learned, a low prediction error has two possible explanations. The model may have learned more about the next observation, or it may have selected a target that is easier to predict. Requiring a nonconstant or even exactly Gaussian output does not distinguish these explanations. We ask whether \emph{every} global minimizer can discard the same predictable variable, even if the evaluation task is fixed in advance and a code of the same dimension can solve it.

\paragraph{Main results.}
We separate three questions that require different quantifiers.
\begin{enumerate}\setlength{\itemsep}{2pt}
\item \emph{What do all minimizers retain?} Theorem~\ref{th:main} gives a common example. Its minimizers vary with the background and are independent of the specified future class.
\item \emph{What can be decoded at a given loss?} Theorems~\ref{th:grid} and~\ref{th:noise} relate loss, accuracy and resolution. Section~\ref{sec:read} treats a deterministic decoder with a fixed sensitivity budget.
\item \emph{What changes the outcome?} Section~\ref{sec:change} studies two modified targets. Section~\ref{sec:dyn} analyzes a separate teacher--student update, including a first step that decreases loss yet raises bounded-readout risk.
\end{enumerate}
Section~\ref{sec:variants} asks whether observing actions or constraining both sides of a projector suffices. Theorems~\ref{th:lewm} and~\ref{th:sadl} distinguish a control decision from a test of variation. Section~\ref{sec:scope} discusses earlier layers and batch coupling. The logical dependencies and scope of formal verification are summarized in \prooflink{app:formal}.

\subsection{Related work}\label{sec:prior}
\paragraph{Feature selection.}
Slow feature analysis already selects functions of the slowest independent source \cite[Section 3.6]{sfa}. Sobal et al.~\cite{slow} observed failures to localize motion in the presence of a static background. Balestriero and LeCun \cite[Proposition 3]{platonic} analyze selection by a product spectrum, including a regime where the leading space consists of nuisance features alone. Luthra et al.~\cite[Appendix D]{which} connect the leading modes of a whitened two-view objective to recoverable downstream tasks. The white part of our argument is closely related to these spectral results. We use a conditional expectation to allow arbitrary predictor functions of the code. We then track the partition of the input space induced by each scalar code.

For a matched-dimensional Gaussian world with a common correlation and a hard Gaussian output constraint, Klindt et al.~\cite[Theorem 1]{world} give a positive identification theorem and also discuss unequal transition rates. Nicollier et al.~\cite{geometry} obtain symmetry and error bounds under geometric and spectral assumptions on the latent space. Our refresh channel, representation dimension and soft penalty differ from those hypotheses. A theorem about a preferred distribution of embeddings does not itself claim sufficiency for every external target.

\paragraph{Global counterexamples.}
Robinson et al.~\cite[Proposition 1]{robinson} exhibit contrastive optima that either suppress or distinguish a feature. Toso et al.~\cite[Lemma 2]{inverse} show that an optimum can omit unstable modes needed for control. Xu \cite[Theorems 1--2]{xu} proves global counterexamples for Gaussian-regularized JEPAs, including per-view finite-batch regularization and settings in which every minimizer retains nuisance variation. Retaining nuisance is logically compatible with retaining the full task. Our finite comparison bounds the entire cost of removing the task coordinate and yields independence of that coordinate at every optimum.

The finite-batch correction in \eqref{eq:ep} is a standard empirical characteristic-function calculation, related to Zhao et al.~\cite[Proposition 4]{zhao}. Das and Chaudhari \cite{das} analyze conflicts between alignment and isotropy. Here the continuous comparison keeps the entire output law fixed. The finite argument prices the change of that law explicitly.

\paragraph{Precision and recoverability.}
Goldfeld et al.~\cite{goldfeld} explain why deterministic codes of discrete inputs can preserve information in very small differences. In one dimension the Gaussian decisions in Appendix~\ref{app:noise} are also classical signal-constellation calculations \cite{pam}. We use them to relate a constraint on two particular training losses to an attainable readout limit, including the contribution of soft regularization.

\section{A prediction task and two training objectives}\label{sec:model}
\subsection{Data and decision rule}
Let $X=(A,B)$ have independent coordinates. To generate $X'$, retain $A$ with probability $\alpha$ and otherwise resample it from its marginal. Independently retain $B$ with probability $\beta$ and otherwise resample it. Throughout $0<\beta<\alpha<1$. Iterating gives a stationary reversible chain. Equivalently, two views can each retain coordinates from a common source with probabilities $\sqrt\alpha,\sqrt\beta$ and use independent replacements. This reproduces the pair law.

For the finite model, $A$ is uniform on $M$ backgrounds and $B=D$ is uniform on $K$ classes. For the continuous model, $A,B$ are standard normals and $D$ bins $B$ into $K$ equiprobable intervals. We fix $Y=D'$ before optimizing. Write $\Acc(V)$ for the best probability of guessing $Y$ from $V$, over all measurable decisions. The posterior is
\begin{equation}
 \Pr(Y=j\mid X)=\beta\one_{\{j=D\}}+(1-\beta)/K. \label{eq:post}
\end{equation}
Thus $\Acc(X)=\beta+(1-\beta)/K$. Sufficiency for $Y$ means equality of the conditional laws given $X$ and given the code. A code depending only on $A$ is independent of $Y$.

Throughout, \emph{background} names the factor with the higher retention probability. Predicting that factor would itself be a legitimate downstream task. We choose the other task to test whether optimization preserves all predictable attributes.

\subsection{Population objectives}
Use the same scalar, square-integrable pointwise encoder $f$ on both observations, with $Z=f(X)$ and $Z'=f(X')$. We allow all such measurable functions, hence all real tables on finite inputs. The first objective is a population model of JEPA self-prediction,
\begin{equation}
 S(f)=\min_p\E(p(Z)-Z')^2,\qquad \E Z=0,\quad \E Z^2=1 . \label{eq:S}
\end{equation}
The predictor sees only $Z$ and may be any measurable square-integrable prediction. The second objective uses the center of two global views and the per-view statistic of LeJEPA \cite[Algorithms 1--2]{le},
\begin{equation}
 F(f)=c\big(\Var Z-\operatorname{Cov}(Z,Z')\big)+\lambda R_N(\Law(Z)),
 \qquad c=(1-\lambda)/2,\quad \lambda=1/20. \label{eq:F}
\end{equation}
Indeed each squared deviation from the center equals $(Z-Z')^2/4$. We average the statistic over independent batches of $N=128$ instances at fixed size. The expectation is taken before optimization.

\paragraph{Expected SIGReg penalty.}
In one output dimension every unit direction is a sign, and either sign gives the same squared discrepancy. For the grid in \cite[Algorithm 1]{le}, let $t_j=5j/8$ for $-8\le j\le8$, $p_j=\exp(-t_j^2/2)$, $w_j=5p_j/8$ with both endpoint weights halved. For independent samples $Z_1,\ldots,Z_N$ in one view write
\[
 \phi_j=\E e^{\ii t_j Z},\qquad \hat\phi_j=N^{-1}\sum_{n=1}^N e^{\ii t_j Z_n}.
\]
Expanding the diagonal and off-diagonal terms gives the exact expected penalty
\begin{equation}
 R_N=\sum_jw_j\,\E N|\hat\phi_j-p_j|^2
 =\sum_jw_j\left[N|\phi_j-p_j|^2+1-|\phi_j|^2\right].\label{eq:ep}
\end{equation}
The second term matters for finite $N$. Although the two views of an instance can be dependent, their statistics are averaged separately. The projection direction can also be shared.
The correction in \eqref{eq:ep} follows from $\E|\hat\phi_j|^2=N^{-1}+(1-N^{-1})|\phi_j|^2$. Equations \eqref{eq:S} and \eqref{eq:F} refer to the stated encoder and head classes throughout.

\section{Why every optimal code can lose the same task}\label{sec:main}
We first state the result for the two objectives. The proof identifies the common mechanism and handles the additional cost of replacing a code on a finite input space.

\Needspace{7\baselineskip}
\pdfbookmark[2]{Theorem 1. Every optimum loses the same task}{mainstatement}
\begin{theorem}[Every optimum loses the same task]\label{th:main}
Set $K=100$, $\alpha=199/200$, $\beta=98/99$ and $M=10\,000$. In the finite model, for each of \eqref{eq:S} and \eqref{eq:F}, a global minimizer exists and every minimizer gives a nonconstant code depending only on $A$. Consequently,
\[
 \Acc(X)=\Acc(B)=0.99,\qquad
 \Acc(f^*(X))=0.01,\qquad I(Y;f^*(X))=0 .
\]
For each $\delta>0$ there is a finite choice of parameters with an accuracy gap greater than $1-\delta$ simultaneously for both objectives.
\end{theorem}

\begin{figure}[htbp]
\centering
\begin{tikzpicture}[x=.94cm,y=.56cm,font=\sffamily\small]
\foreach \y/\lab/\widthb/\value/\col in
 {3/{Full current input}/8.91/{99\%}/teal,2/{Scalar task code}/8.91/{99\%}/teal,
 1/{JEPA, any minimizer of $S$}/.09/{1\%}/rust,0/{LeJEPA, any minimizer of $F$}/.09/{1\%}/rust}{
\node[anchor=east] at (-.18,\y){\lab};
\fill[mist] (0,\y-.18) rectangle (9,\y+.18);
\fill[\col] (0,\y-.18) rectangle (\widthb,\y+.18);
\node[anchor=west,text=\col,font=\sffamily\bfseries] at (9.14,\y){\value};}
\end{tikzpicture}
\caption{Bayes accuracy for the next class in Theorem~\ref{th:main}. All four bars concern the same joint law. The scalar task code is a standardized current class. The two lower bars quantify over all minimizers of each objective.}\label{fig:task}
\end{figure}
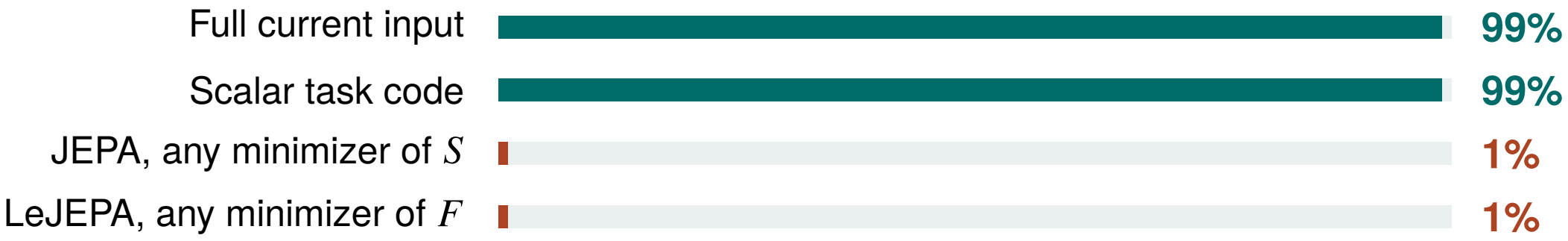

The result concerns a specific loss of information. If an optimal finite table has $r$ distinct values, it permits accuracy $[1+\alpha(r-1)]/M>1/M$ for predicting the next background index. Indeed, a decoder can recover one current index per value, and the next index is either retained or redrawn. Thus the same representation can make a useful prediction about the background and no useful prediction about $Y$.

\subsection{The cost of depending on the task factor}
Let $T$ be the conditional expectation operator, $Tg(X)=\E[g(X')\mid X]$. We use $\|\cdot\|_2$ for the $L^2$ norm under the stationary law.
Put $m=\E Z$ and decompose $Z-m=U+V+I$, where $U=\E[Z\mid A]-m$, $V=\E[Z\mid B]-m$ and $I$ is the residual. Independence implies $\E[I\mid A]=\E[I\mid B]=0$ and pairwise orthogonality. Denote their squared $L^2$ norms by $a,b,i$, respectively. Define
\[
 h=b+i=\E\Var(Z\mid A),\qquad
 T(f-m)(X)=\E[Z'-m\mid X]=\alpha U+\beta V+\alpha\beta I.
\]
The last identity follows by conditioning on the two refresh coins. Thus $h=0$ exactly when $f$ is a function of $A$ almost surely. Positive $h$ alone need not imply positive mutual information with $B$.

\begin{lemma}[Loss decomposition]\label{lem:energies}
Let $s=a+b+i$ and $e_f=\|\E[Z'\mid X]-\E[Z'\mid Z]\|_2^2$. Using the prediction formula in \eqref{eq:S} before imposing its normalization, we have
\begin{align}
 S(f)&=s-\alpha^2a-\beta^2b-\alpha^2\beta^2i+e_f, \label{eq:decompS}\\
 \operatorname{Cov}(Z,Z')&=\alpha a+\beta b+\alpha\beta i.\label{eq:decompC}
\end{align}
In particular, for each feasible white code,
\begin{equation}
 S(f)-(1-\alpha^2)\ge\gamma_S h,\qquad
 \gamma_S=\alpha^2-\beta^2>0.\label{eq:white}
\end{equation}
\end{lemma}
\begin{proof}
Conditional expectation onto functions of $Z$ is an orthogonal projection. Its error for $Z'$ splits into the error of prediction from $X$ and $e_f$ by the tower property. By stationarity the first term is $s-\|T(f-m)\|_2^2$. Orthogonality gives \eqref{eq:decompS} and, on taking the inner product of $f-m$ with $T(f-m)$, also \eqref{eq:decompC}. With $s=1$ the excess over $1-\alpha^2$ is exactly $\gamma_S h+\beta^2(1-\alpha^2)i+e_f$.
\end{proof}

\subsection{What a marginal constraint can guarantee}
The following comparison uses only the existence of a background code realizing the prescribed law and the affine predictor of this code. A continuous background provides one way of meeting this assumption.

\begin{proposition}[Equal-law comparison]\label{th:law}
Suppose the admissible class contains, for each code, a function of $A$ with the same law and admits the affine background predictor. Extend $S$ to unstandardized codes and put
\[
 J=u S+v(\Var Z-\operatorname{Cov}(Z,Z'))+\mathcal R(\Law(Z)),
 \qquad u,v\ge0,\quad u+v>0.
\]
For \emph{every} marginal cost $\mathcal R$, including hard law constraints, all global minimizers with finite value, if any, depend only on $A$. In fact, for each finite-cost $f$ there is an equal-law $g(A)$ with
\begin{align}
 J(f)-J(g)
 &=\big[u(\alpha^2-\beta^2)+v(\alpha-\beta)\big]h \notag\\
 &\quad+\big[u\beta^2(1-\alpha^2)+v\beta(1-\alpha)\big]i+u e_f,\label{eq:gap}\\
 e_f&=\E\big(\E[Z'\mid X]-\E[Z'\mid Z]\big)^2.\notag
\end{align}
\end{proposition}
\begin{proof}
Choose such a $g$. Its conditional mean in the next view is $m+\alpha(g-m)$ even given $X$. This affine predictor uses only $g$, hence $e_g=0$. For $g$ all the variance $s$ is in the background component. Apply Lemma~\ref{lem:energies} to $f$ and $g$ and subtract. The marginal penalties cancel and the coefficient of $h$ is positive.
\end{proof}
For a scalar background with continuous CDF $F_A$, the unrestricted measurable class admits $g(A)=Q_f(F_A(A))$, with $Q_f$ the generalized code quantile. Here $F_A(A)$ is uniform. The comparison also applies to vector outputs with squared Hilbert norm if the stated realization condition holds. For example, under an exact standard Gaussian constraint in dimension $d$, an independent standard Gaussian background block of dimension $d$ already has the required law if it refreshes as a whole.

A table with a unique nonzero entry places mass $1/(MK)$ away from zero. No deterministic function of the uniform background alone can reproduce this mass when $K>1$. We therefore allow the replacement to change the marginal and account for the change in \eqref{eq:ep}.
\begin{lemma}[Finite replacement and attainment]\label{lem:row}
In the finite model take $g(a)=f(a,J_a)$ with independent uniform column choices $J_a$, fixed across all views and batches. Write $W=\sum_jw_jt_j^2$. Then
\begin{equation}
 F(f)-\E_g F(g)\ \ge\ \gamma_F h,\qquad
 \gamma_F=c\left(\alpha-\beta+\frac{1-\alpha}{M}\right)
          -\frac{\lambda(N-1)}{M}W . \label{eq:finite}
\end{equation}
For the parameters of Theorem~\ref{th:main}, $\gamma_F>1/4000$. In the finite example, $F$ attains its minimum and no constant attains it.
\end{lemma}
The proof in \prooflink{app:replacement} bounds the change in the regularizer by a multiple of $h/M$. The alignment advantage is of order $h$ at fixed rates. The distinction is essential when the input has few background states.

\subsection{Proof of Theorem~\ref{th:main}}
\begin{proof}
\emph{White self-prediction.}
A centered unit-variance background code exists on the even background set. Predicting its next value by $\alpha Z$ gives loss $1-\alpha^2$. By \eqref{eq:white}, every minimizer must have $h=0$. Its variance is one by feasibility.

\emph{Soft regularization.}
Lemma~\ref{lem:row} supplies attainment and excludes constants. If $h>0$, \eqref{eq:finite} gives $\E_g F(g)<F(f)$. At least one deterministic table then has strictly lower loss. Every minimizer thus has $h=0$.

\emph{The prediction task.}
For each of the two losses, $h=0$ means $Z=g(A)$ almost surely. Since $A$ is independent of $(D,Y)$, the conditional law of $Y$ given $Z$ is uniform. Even a randomized classifier then scores exactly $1/K$. From \eqref{eq:post}, guessing $D$ from the full input or from $B$ gives $\beta+(1-\beta)/K=99/100$, and no decision can do better. This proves the fixed instance.

\emph{Arbitrary gaps.}
Choose $K$ large enough and $\beta$ close enough to one that $\beta(1-1/K)>1-\delta$. Fix $\max(.9,\beta)<\alpha<1$. Choose an even $M$ with $(M/2)(\alpha-\beta)>100$. Then $W<171/50$ gives $\gamma_F>0$. The same balanced witness excludes constants and both comparisons apply. The accuracy gap is $\beta(1-1/K)$ by \eqref{eq:post}. The distribution changes with the parameters.
\end{proof}
\paragraph{Continuous extension (analytic proof).} For the continuous model with the same rates and task, the white proof applies verbatim. Proposition~\ref{th:law} with $u=0$, $v=c$ and $\mathcal R=\lambda R_N$ forces all soft minima to be background codes. Appendix~\ref{app:replacement} supplies the continuous existence argument. Thus the same task accuracies hold.

\section{What changes just above the minimum?}\label{sec:near}
\subsection{Classification at a fixed excess loss}
Return to the finite parameters of Theorem~\ref{th:main}. For $J=S,F$ put $\Delta_J=J-\min J$ and
\[
 \mathcal C_J(e)=\{\Acc(f(X)):\Delta_J(f)=e\},
 \qquad \kappa=\alpha^2(1-\beta^2).
\]
The training predictor in $S$ is optimized separately for each code. In particular, the loss level cannot be adjusted by using a deliberately suboptimal predictor.

\pdfbookmark[3]{Theorem 2. Exact loss levels}{exactstatement}
\begin{theorem}[Exact loss levels]\label{th:grid}
At $e=0$ both sets consist only of $1/K$. For $S$ at every $0<e<\kappa$, and for $F$ at every $e>0$, the set is exactly
\begin{equation}
 \mathcal C_J(e)=\left\{\frac1K+\frac{\beta q}{MK}:q=0,1,\ldots,M(K-1)\right\}.
 \label{eq:grid}
\end{equation}
Thus 990,001 distinct accuracies, including 1\% and 99\%, occur at each sufficiently small positive excess. A positive excess \emph{budget} also gives the entire grid.
\end{theorem}

\begin{proof}
Let $n_{zd}$ count the rows in which column $d$ carries code $z$. The best decision for the current class chooses a maximal count at each observed value. By \eqref{eq:post},
\[
 \Acc(f(X))=\frac{1-\beta}{K}+\frac{\beta}{MK}\sum_z\max_d n_{zd}.
\]
The sum is an integer between $M$ and $MK$, as seen by averaging over classes for the lower bound and summing for the upper bound. Thus $q=\sum_z\max_d n_{zd}-M$. The grid concerns individual deterministic codes, with optimal decisions for each. It requires no random mixtures of encoders.
For the converse, \prooflink{app:local} constructs a partition for each integer near the minimum. \prooflink{app:range} extends the white construction to the entire open interval by choosing one of three background modes to avoid collisions. The soft loss can be raised arbitrarily by scaling. Zero excess follows from Theorem~\ref{th:main}. Taking the union up to any positive budget gives the entire grid.
\end{proof}

The grid enumerates what is possible. It assigns no probabilities to the different outcomes. In particular, the existence of an accurate code at arbitrarily small excess gives no lower bound on the probability that an optimizer will find one.

\subsection{A binary example}
The discontinuity is already visible with two independent balanced signs $A,D$. Use retention rates $\alpha=0.9$ and $\beta=0.6$ and define
\[
 Z_t=\sqrt{1-t^2}A+tD,\qquad 0\le t\le0.4.
\]
The sign of $Z_t$ recovers $A$. Subtracting the background term recovers $D$ for all $t>0$. At $t=0$ both classes give the same value for a fixed background. The conditional predictor $\alpha\sqrt{1-t^2}A+\beta tD$ can be evaluated from the code throughout, including at zero where its second term vanishes. Straight substitution gives
\[
 \Delta_S(Z_t)=0.45t^2,\qquad
 \Acc(Z_t)=\begin{cases}
 0.8 & t>0,\\
 0.5 & t=0 .
 \end{cases}
\]
The objective is smooth along this path. The jump comes from the decision rule's ability to distinguish two arbitrarily close real numbers.

\begin{figure}[htbp]
\centering
\begin{tikzpicture}[x=.945cm,y=1cm,font=\rmfamily\footnotesize]
\foreach \x in {0,8.1}{
 \draw[axis] (\x,0) -- ++(6.28,0);
 \draw[axis] (\x,0) -- ++(0,2.45);}
\node[anchor=west,font=\rmfamily\bfseries\small] at (0,2.89){A \quad Excess training loss};
\node[anchor=west,font=\rmfamily\bfseries\small] at (8.1,2.89){B \quad Best accuracy with background given};
\draw[teal,very thick] plot[domain=0:6,samples=80] (\x,{2.25*(\x/6)^2});
\node[left] at (0,2.25){.0045};\node[left] at (0,0){0};
\node[left] at (8.1,2.25){80\%};\node[left] at (8.1,0){50\%};
\draw[teal,very thick] (8.1,2.25)--(14.1,2.25);
\draw[rust,very thick] plot[smooth] coordinates {(8.10000,0.00000) (8.20000,0.07478) (8.30000,0.14943) (8.40000,0.22382) (8.50000,0.29783) (8.60000,0.37132) (8.70000,0.44418) (8.80000,0.51628) (8.90000,0.58751) (9.00000,0.65776) (9.10000,0.72692) (9.20000,0.79490) (9.30000,0.86158) (9.40000,0.92689) (9.50000,0.99074) (9.60000,1.05307) (9.70000,1.11378) (9.80000,1.17284) (9.90000,1.23018) (10.00000,1.28575) (10.10000,1.33952) (10.20000,1.39146) (10.30000,1.44154) (10.40000,1.48974) (10.50000,1.53605) (10.60000,1.58048) (10.70000,1.62301) (10.80000,1.66367) (10.90000,1.70247) (11.00000,1.73943) (11.10000,1.77458) (11.20000,1.80794) (11.30000,1.83955) (11.40000,1.86945) (11.50000,1.89769) (11.60000,1.92432) (11.70000,1.94937) (11.80000,1.97290) (11.90000,1.99497) (12.00000,2.01563) (12.10000,2.03494) (12.20000,2.05296) (12.30000,2.06973) (12.40000,2.08533) (12.50000,2.09981) (12.60000,2.11322) (12.70000,2.12562) (12.80000,2.13707) (12.90000,2.14762) (13.00000,2.15733) (13.10000,2.16625) (13.20000,2.17443) (13.30000,2.18191) (13.40000,2.18875) (13.50000,2.19499) (13.60000,2.20067) (13.70000,2.20583) (13.80000,2.21051) (13.90000,2.21476) (14.00000,2.21859) (14.10000,2.22206)};
\draw[teal,fill=white,thick] (8.1,2.25) circle (2.3pt);
\fill[teal] (8.1,0) circle (2.5pt);
\node[teal,fill=white,inner sep=1pt] at (12.75,2.53){exact reading};
\node[rust,anchor=west] at (10.48,1.27){$\sigma=0.04$};
\foreach \x in {0,8.1}{
 \node[below] at (\x,0){0};\node[below] at (\x+3,0){.05};
 \node[below] at (\x+6,0){.10};\node[below] at (\x+3,-.39){signal amplitude $t$};}
\end{tikzpicture}
\caption{Excess loss and optimal prediction of the next sign in the binary example. In panel B the decoder also knows the background. Under independent Gaussian noise of standard deviation $\sigma>0$, subtracting the background gives two means $\pm t$, hence accuracy $0.5+0.3[2\Phi(t/\sigma)-1]$. This curve is an upper bound when the background is hidden.}\label{fig:binary}
\end{figure}
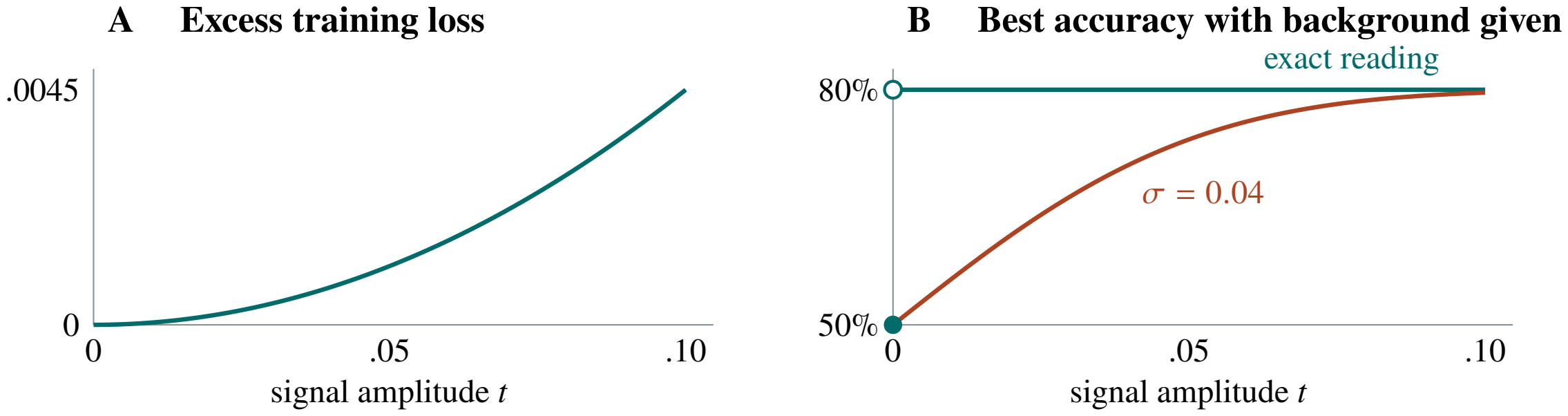

\subsection{A sharp scale for noisy readout}
Return to the finite 100-class experiment of Theorem~\ref{th:main}.
Take standardized readout noise $W_0$ independent of the process and define the best accuracy within a budget
\[
 B_J(\varepsilon,\sigma)=
 \sup_{\Delta_J(f)\le\varepsilon}\Acc\big(f(X)+\sigma W_0\big).
\]
The worst accuracy in this budget is always $1/K$. We add noise at readout time in the original units of the scored output. No noise is added to the training criterion.
\paragraph{Readout conditions.}
For the Gaussian case we take all measurable classifiers. Write $\Phi$ for the standardized noise distribution function and $\tau(x)=\Phi(x/2)-\Phi(-x/2)$. We use three decision properties. For two means distance $d$ apart, the difference in the probabilities of any decision event is at most $\tau(d/\sigma)$. A threshold at $t$ is available, with lower-tail probability $\Phi((t-z)/\sigma)$ at mean $z$. Finally, a decoder that always succeeds for errors of magnitude less than $d/2$ achieves current-class accuracy at least $\tau(d/\sigma)$. Assume $\tau$ is nondecreasing and concave for $x\ge0$, with $\tau(0)=0$, $\tau(1)>0$, $\tau(x)<1$ at finite $x$, $\tau(x)\to1$ at infinity, and $\tau(x)\le Cx$ for $x\ge0$.

The standard Gaussian has these properties. The densities with different means cross at the midpoint, giving the first property by integration. The remaining two use ordinary thresholds and the probability of a centered interval. The derivative $\tau'(x)=L_0\exp(-x^2/8)$, with $L_0=(\int_{\R} e^{-u^2/2}\,du)^{-1}$, gives the shape conditions. For the bounds below take $\gamma_S=\alpha^2-\beta^2$ and use the conservative $\gamma_F=1/4000$ guaranteed by Lemma~\ref{lem:row}.

\pdfbookmark[3]{Theorem 3. Readout noise and training precision}{noisestatement}
\begin{theorem}[Readout noise and training precision]\label{th:noise}
Under these readout conditions, for $J\in\{S,F\}$, $\varepsilon\ge0$ and $\sigma>0$,
\begin{equation}
 B_J\le\frac1K+\frac{\beta(K-1)}K
 \tau\left(\frac{\sqrt{2K\varepsilon/\gamma_J}}{(K-1)\sigma}\right).
 \label{eq:noise}
\end{equation}
Moreover, uniformly over $\sigma>0$ and all sufficiently small $\varepsilon>0$,
\[
 B_J(\varepsilon,\sigma)-1/K\ \asymp\
 \min\{1,\sqrt\varepsilon/\sigma\}.
\]
The comparison constants may depend on the fixed process, objective and noise law. As $\varepsilon\downarrow0$, the best accuracy tends to $.99$ exactly when $\sigma/\sqrt\varepsilon\to0$, and to $.01$ exactly when this ratio diverges.
\end{theorem}

\paragraph{Proof idea.}
Revealing the background and summing adjacent testing inequalities gives the upper bound. In the reverse direction a class offset of $(2d-99)\sqrt\varepsilon/500$ fits the budget for both objectives. Threshold and nearest-value rules give the two endpoint estimates. See \prooflink{app:bound} for the proof.

\begin{corollary}[Order of limits]\label{cor:limits}
The two orders of taking the optimal-loss and exact-readout limits give different accuracies.
\begin{equation}
 \lim_{\varepsilon\downarrow0}\lim_{\sigma\downarrow0}B_J(\varepsilon,\sigma)=.99,\qquad
 \lim_{\sigma\downarrow0}\lim_{\varepsilon\downarrow0}B_J(\varepsilon,\sigma)=.01.
 \label{eq:swap}
\end{equation}
\end{corollary}
\begin{proof}
At every fixed positive budget Theorem~\ref{th:grid} gives a code that recovers the current class. Its finitely many distinct values have a positive minimum separation. Nearest-value decoding therefore recovers the class with probability tending to one as $\sigma\downarrow0$. Equation~\eqref{eq:post} gives the first limit. For fixed $\sigma>0$, \eqref{eq:noise} and the chance lower bound give the second.
\end{proof}

When $\sigma/\sqrt{\varepsilon}\to s\in(0,\infty)$, the limiting accuracy lies strictly between these endpoints. \prooflink{app:transition} gives exact variational formulas for both objectives.
\section{What a bounded decoder can recover}\label{sec:read}
Gaussian readout noise limits resolution. A bound on the sensitivity of a deterministic decoder gives a different operational question. We can solve it exactly without choosing a noise distribution.

\subsection{A sharp tradeoff on four states}
Use two independent balanced signs $A,B$ with the refresh dynamics of Section~\ref{sec:model}. Predict the numerical value of $B'$ and impose $|h(x)-h(y)|\le L|x-y|$, $L\ge0$. Write $Q_L(f)$ for the infimum of $\E(h(f)-B')^2$ over such heads. Since $\E[B'\mid A,B]=\beta B$, the risk splits as
\[
 \E(h(f)-B')^2=1-\beta^2+\E(h(f)-\beta B)^2.
\]
The last term is the excess task risk. The bound on the downstream head does not restrict the training predictor in $S$. Set $\Delta=\alpha^2-\beta^2$.

\pdfbookmark[3]{Theorem 4. Sharp risk under a training budget}{t4statement}
\begin{theorem}[Sharp risk under a training budget]\label{th:front}
For $r\ge0$ with $5r^2\le1$, the best achievable risk among white codes with $S(f)\le 1-\alpha^2+\Delta r^2$ is
\begin{equation}
 \min_f Q_L(f)=1-\beta^2+(\beta-Lr)_+^2. \label{eq:front}
\end{equation}
The bound is attained at equality in the loss budget.
\end{theorem}
\begin{proof}
Each centered unit-variance table has the unique expansion $f=aA+bB+c_0 AB$, $a^2+b^2+c_0^2=1$. Equation~\eqref{eq:white} implies $b^2+c_0^2\le r^2$. Write $U=h(f)$. Conditional on $A$ the two values of $U$ differ by at most $2L|b+c_0 A|$. Hence
\[
 \|U-\E[U\mid A]\|_2^2\le L^2(b^2+c_0^2)\le L^2r^2 .
\]
The conditional mean of $B$ given $A$ is zero. Project off the functions of $A$ in $U-\beta B$ and use the reverse triangle inequality. This proves the lower bound.

Take $a=\sqrt{1-r^2}$, $f=aA+rB$. Since $a\ge2r$, the function
\[
 D_a(z)=\big|a-|z+a/2|\big|-a/2
\]
is 1-Lipschitz and $D_a(aA+rB)=rB$ on all four inputs. Thus $p(z)=\alpha z+(\beta-\alpha)D_a(z)$ gives the full conditional mean of $f(X')$. The training loss is $1-\alpha^2a^2-\beta^2r^2$. Clipping $LD_a$ to $[-\beta,\beta]$ gives $\min(Lr,\beta)B$, which attains \eqref{eq:front}.
\end{proof}

For $\alpha=.9$, $\beta=.6$ and $r=.1$, exact reading identifies both signs. A 1-Lipschitz readout still incurs squared risk $.89$ against the full-input risk $.64$. A gain of six is sufficient to close this gap. The difficulty depends on the decoder even in a noiseless experiment.

\subsection{Two endpoints at exactly the same optimized loss}\label{sec:vector}
Let $A,B$ now be independent vectors of $d\ge2$ independent balanced signs. Each coordinate refreshes independently with its own coin and the rate of its block. Use centered codes with identity covariance. Both losses are averaged over coordinates. The Lipschitz bound is in Euclidean distance. Define
\[
 s^2=\frac{d\Delta r^2}{(d-1)\alpha^2(1-\alpha^2)},\qquad
 0\le r,\quad 5r^2\le1,\quad s^2<1/2 .
\]

\pdfbookmark[3]{Theorem 5. Equal-loss risk endpoints}{t5statement}
\begin{theorem}[Equal-loss risk endpoints]\label{th:vector}
At $S(f)=1-\alpha^2+\Delta r^2$, with an optimal training head fitted separately for each code,
\[
 \min_f Q_L(f)=1-\beta^2+(\beta-Lr)_+^2,\qquad \max_f Q_L(f)=1 .
\]
Both extrema occur for white codes. No assertion about the intervening risks is needed.
\end{theorem}
\begin{proof}
Use the Hilbert norm $\|U\|^2=\E|U|_2^2/d$. Products of coordinate signs form an orthonormal basis, since the product of any two distinct characters contains an unpaired sign and their number equals the number of states. A product involving $i$ background and $j$ task signs has multiplier $\alpha^i\beta^j$ by conditional independence. Group the normalized coefficients into centered background modes and modes with $j>0$. Their absolute multipliers are bounded by $\alpha$ and $\beta$. The latter modes have total squared mass $m=\|f-\E[f\mid A]\|^2$. Parseval's identity gives
\[
 S(f)\ge1-\|Tf\|^2\ge 1-\alpha^2+\Delta m .
\]
Thus $m\le r^2$. Put $U=h(f)$ and $U_0=h(\E[f\mid A])$. Then $\langle U_0,B\rangle=0$ and $\|U-U_0\|\le Lr$. Testing $U-\beta B$ against $B$ proves the same lower bound as in Theorem~\ref{th:front}. Applying the four-state construction independently in each coordinate achieves equality, since summing the squared coordinate inequalities preserves the Lipschitz bound. The zero decoder ensures $Q_L\le1$.

For the opposite endpoint set $s\ge0$, $t=\sqrt{1-s^2}$ and use only background signs,
\[
 f_1=A_1,\qquad f_i=(t+s A_1)A_i\quad(2\le i\le d).
\]
Conditioning on $A_1$ shows zero cross moments, and $\E(t+sA_1)^2=1$. Since $t>s$, division recovers $A_i$ from $f_1,f_i$. The full conditional means are $\alpha A_1$ and $\alpha t A_i+\alpha^2s A_1A_i$. Consequently
\[
 S(f)=1-\frac{\alpha^2+(d-1)(\alpha^2t^2+\alpha^4s^2)}{d}
     =1-\alpha^2+\Delta r^2 .
\]
All outputs are independent of $B'$, so every head has risk $1+\|h(f)\|^2$. This proves attainment of the upper endpoint.
\end{proof}
The distribution of the two codes may differ. The quantities matched here are the mean, covariance and optimized loss. The lower endpoint requires genuinely usable separation when $L$ is fixed.

\section{Two ways to change the selected representation}\label{sec:change}
In Theorem~\ref{th:main} the target can change with the code. A fixed target can prevent state mergers when its conditional means are sufficiently separated. Alternatively one can discount predictability already explained by a known cue.

\subsection{A fixed scalar target for a finite transition}
Let $X$ be uniform on $n\ge2$ observable states, let $P$ be a stochastic matrix to a finite future alphabet, and fix a real vector $q$ on that alphabet before learning. Write $\mu=Pq$ and $\Delta_q=\min_{i\ne j}|\mu_i-\mu_j|$. For a code $f$ and readout $r$, let $\eta$ denote the excess squared error for predicting $q(X')$ over its error given $X$.

\pdfbookmark[3]{Theorem 6. A fixed future target}{t6statement}
\begin{theorem}[A separation test and a sufficient repair]\label{th:fixed}
A target with $\Delta_q>0$ exists if and only if the rows of $P$ are distinct. For such a target,
\begin{equation}
 \eta=\frac1n\sum_i(r(f(i))-\mu_i)^2<\frac{\Delta_q^2}{2n}
 \quad\Longrightarrow\quad f\text{ is injective}. \label{eq:repair}
\end{equation}
Every decision based on $X$ can then be implemented from $f(X)$. If $r$ has Lipschitz constant at most $L>0$, each pair satisfies
\[
 \|f(i)-f(j)\|\ge \frac{(\Delta_q-\sqrt{2n\eta})_+}{L},\qquad i\ne j .
\]
For any nonnegative training criterion $J$, take a feasible comparator with exact prediction of $\mu$ and cost $C$ under $J$. Every pair within $\varepsilon$ of the infimum of $J+\omega\,\E(r(f(X))-q(X'))^2$, $\omega>0$, is injective whenever $(C+\varepsilon)/\omega<\Delta_q^2/(2n)$.
\end{theorem}
\begin{proof}
Identical rows cannot be separated. Otherwise each pair defines a nonzero linear functional $\ell_{ij}=P_i-P_j$. Choose a vector avoiding their kernels by induction. Given a vector good for the first $k$ pairs, choose a direction nonzero on the next functional. Along the corresponding line each previous functional vanishes for at most one parameter, as does the new one. A parameter outside this finite set exists. The final minimum separation is positive by finiteness.

Expanding around the row mean cancels the cross term and gives \eqref{eq:repair}'s identity. If two states share a prediction $u$, then
\[
 (u-\mu_i)^2+(u-\mu_j)^2
   =2\left(u-\tfrac{\mu_i+\mu_j}2\right)^2+\tfrac12(\mu_i-\mu_j)^2.
\]
The midpoint attains the pairwise minimum. For a closest pair, mapping both to the midpoint and all other states to their own means attains the threshold with an unrestricted scalar code. Below it, invert $f$ on its finite range and extend any desired decision arbitrarily outside it. More generally, the sum of the two absolute errors is at most $\sqrt{2n\eta}$. Apply the triangle inequality and the bound on $r$.

The joint objective at an approximate minimum is bounded by its value at the comparator plus $\varepsilon$. Subtracting the irreducible risk and using $J\ge0$ gives $\omega\eta\le C+\varepsilon$. The standardized $\mu$ supplies a comparator if that table has finite $J$ and its affine inverse is an admissible head.
\end{proof}

For the product refresh kernel, summing a row over either output coordinate recovers a single-coordinate transition row. Those rows differ whenever their source states differ because both rates are positive. The theorem therefore applies to the same finite process as Theorem~\ref{th:main}. Its guarantee requires a fixed observable alphabet and a separation margin. A very small margin can make the bound impractical. It provides no guarantee of efficient identification of states in raw video.

\subsection{Subtracting prediction explained by a cue}
Return to the four-state model. A balanced cue $C$ measures $A$ through a binary channel with $\E[C\mid A]=\rho A$ and independent noise. For $f=aA+bB+c_0AB$, form the advantage of a head $p$ over the optimal prediction of the next code from $C$,
\[
 H(f,p)=1-\rho^2\alpha^2a^2-\E(p(f)-f(X'))^2 .
\]
Under stationarity and reversibility let $X_-,X_+$ denote the previous and next state, conditionally independent given $X$. The cue noise is independent of them given $X$. Define
\[
 G(f)=\E[(f(X_-)-\rho\alpha a C)(f(X_+)-\rho\alpha a C)] .
\]
\pdfbookmark[3]{Theorem 7. A selection threshold}{t7statement}
\begin{theorem}[Selection threshold]\label{th:cue}
On the white sphere,
\[
 H(f,p)=G(f)-\E(p(f)-Tf)^2,\qquad
 G(f)=\alpha^2(1-\rho^2)a^2+\beta^2b^2+\alpha^2\beta^2c_0^2 .
\]
Both maximizations select only $\pm B$ if $\beta^2>\alpha^2(1-\rho^2)$, and only $\pm A$ under the reverse strict inequality. At equality every unit mixture of $A,B$ maximizes $G$.
\end{theorem}
\begin{proof}
Condition on $X,C$. The two neighbors have common conditional mean $Tf$ and independent residuals. Also $\E[Tf\mid C]=\rho\alpha aC$. Expanding the product gives $\|Tf\|_2^2-\rho^2\alpha^2a^2$. The training prediction formula gives the discrepancy. The interaction coefficient is strictly smaller than $\beta^2$. The other two coefficients are each attained by the corresponding signed coordinate and its affine predictor. Under a strict gap, equality forces both losing coefficients of the code to vanish.
\end{proof}

\begin{corollary}[Stability and initialization]\label{cor:cue}
Write $u=\alpha^2(1-\rho^2)$, $v=\beta^2$ and $w=\alpha^2\beta^2$, with $\Gamma=v-\max(u,w)>0$. If a score differs uniformly from $G$ by at most $\delta$ and a unit code is within $\varepsilon$ of its maximum, then
\[
 a^2+c_0^2\le(\varepsilon+2\delta)/\Gamma,\qquad
 \E(\beta b f-\beta B)^2\le \beta^2(\varepsilon+2\delta)/\Gamma .
\]
For the diagonal update multiplying the coordinates by $1+\eta u,1+\eta v,1+\eta w$ and dividing by the same positive number at each step, $\eta>0$, a nonzero $b_0$ gives
\[
 \frac{a_n^2+c_n^2}{b_n^2}\le
 \left(\frac{1+\eta\max(u,w)}{1+\eta v}\right)^{2n}
 \frac{a_0^2+c_0^2}{b_0^2}.
\]
An initially zero task coefficient remains zero.
\end{corollary}
\begin{proof}
Comparison at $B$ and at the chosen code gives $v-G(f)\le\varepsilon+2\delta$. The gap bounds this difference below by $\Gamma(a^2+c_0^2)$. Orthogonality gives the excess task risk $\beta^2(1-b^2)$. For the iteration, cancel the common divisor in each ratio and iterate. Multiplication preserves zero.
\end{proof}
The cue changes the criterion. Its benefit depends on its correlation with the more persistent factor. The diagonal update is an explicit optimization model, and the formula does not describe general neural network training.

\section{Collapse along a training trajectory}\label{sec:dyn}
The preceding theorems compare solutions of population objectives. To ask whether a particular update can destroy predictive information we need a dynamical model. We change the observation process and use a nonlinear encoder with a moving target. All claims in this section refer to the specified deterministic population updates.

\subsection{A nonlinear student with a moving teacher}
Draw $X$ uniformly on $[-1,1]$. Independently at each transition, set $X'=X$ with probability $3/4$ and $X'=-X$ otherwise. This process is stationary. Write
\[
 z_w(x)=\tanh(wx),\qquad p_{a,b}(z)=az+bz^3,\qquad
 \mathcal L(w,v,a,b)=\tfrac12\E[p_{a,b}(z_w(X))-z_v(X')]^2 .
\]
Take a simultaneous gradient step of size $1/4$ in $w,a,b$ holding $v$ fixed. Update the teacher by $v^+=.9v+.1w^+$. Put $m=\max(|w|,|v|)$ and let $R_L(w)$ be the best mean squared risk for $X'$ given $z_w(X)$ under an $L$-Lipschitz readout, in the sense of an infimum. The target $X'$ is fixed when comparing risks at different training steps.

\pdfbookmark[3]{Theorem 8. A nonlinear collapse trajectory}{t8statement}
\begin{theorem}[Attraction to a constant and loss of readout quality]\label{th:collapse}
Every state $(0,0,a,b)$ is fixed, as is $(w,w,1/2,0)$. If initially $m\le .01$, $.8\le a\le1.2$ and $|b|\le.5$, then
\[
 \sup_{|x|\le1}\max(|z_{w_n}(x)|,|z_{v_n}(x)|)\le .999^n m_0,
 \qquad \mathcal L_n\longrightarrow0.
\]
From $(1/200,1/200,1,1/4)$, the code is injective at every finite iterate. Nevertheless the first update strictly decreases $\mathcal L$ and strictly increases $R_L$ for every $0<L\le100$.
\end{theorem}

The trajectory illustrates a distinction between exact and stable recovery. A finite iterate admits a measurable inverse, but a fixed sensitivity budget prevents arbitrarily large amplification. We prove the estimates in \prooflink{app:dyn}.

\subsection{Two interventions on the same update}
Let $V(w)=\E z_w(X)^2$ and $\mathcal R(w)=\E(z_w(X)-X')^2$. Use the same step and teacher rule with the indicated loss.

\begin{proposition}[Variance and an external target]\label{prop:anchor}
Adding $2(V(w)-1/4)^2$ leaves $(0,0,a,b)$ fixed. From the nonzero initialization of Theorem~\ref{th:collapse}, the new trajectory has $m_n>.01$ for some $n\le24$.

For $\mathcal L_\ell=\mathcal L+\ell\mathcal R$, a step from $(0,0,a,b)$ instead gives $(\ell/12,\ell/120,a,b)$. For any initial $m\le.01$, $.75\le a\le1.25$, $|b|\le1$ and $1/2\le\ell\le3$,
\[
 w^+\ge 1/40,\qquad
 \mathcal L_\ell^+\le\mathcal L_\ell-1/2000,\qquad
 R_1(w^+)\le R_1(w)-1/400 .
\]
For horizon $n+1$ the risk of $2^{-n}z_{w^+}(X)$ against $X_{n+1}$ improves on the risk of $2^{-n}z_{|w|}(X)$ by at least $4^{-n}/400$ for every $n\ge0$.
\end{proposition}
The last statement concerns many prediction horizons after one training step. It follows from the conditional mean $2^{-(n+1)}X$ and the one-step estimate. The comparison uses the displayed readouts. The proof of all claims appears in \prooflink{app:dyn}.

\subsection{Protecting a recovered direction}
The next construction considers multiple parameter updates. On $n$ rows of fixed features $B\in\R^{n\times p}$ take a centered target vector $m\in\R^n$, $B^\top m\ne0$. Let $v\in\R^k$ be a centered unit vector. Use row layer normalization with offset $\xi>0$, unit scale and zero bias, so that on a head $\theta=uv^\top$ the output has rows
\[
 W_i(u)=\frac{(Bu)_i}{\sqrt{\xi+(Bu)_i^2/k}}\,v^\top .
\]
For general $\theta$ write $W(\theta)$ for the normalized rows of $B\theta$. Write $\bar W$ for the matrix after subtracting column means and define
\[
 \mathcal E_L(W,m)=\inf_{|h_i-h_j|\le L\|W_i-W_j\|_2}
       \sum_{i=1}^n(h_i-m_i)^2 .
\]
\begin{proposition}[One direction recovered and retained]\label{prop:guard}
Suppose $J$ has zero derivative on every coordinate line at $u=0$. Start from zero and update all coordinates simultaneously by subtracting $\eta>0$ times the corresponding partial derivatives of
\[
 J(u)+(\ell/n)\sum_i (W_i(u)v-m_i)^2,\qquad \ell>0.
\]
For every $L>0$, the resulting $W_*$ has centered rank one and $\mathcal E_L(W_*,m)<\mathcal E_L(0,m)$. There is a radius $b_*>0$ such that any sequence kept within $\|\bar W-\bar W_*\|_F\le b_*$ retains rank at least one and this strict improvement at every step. For any other target $y$ and $K_0\ge0$,
\[
 \sqrt{\mathcal E_{K_0}(W,y)}
 \le \sqrt{\mathcal E_{K_0}(W_*,y)}+K_0 b_* .
\]
\end{proposition}
\begin{proof}
The update gives $u=2\eta\ell B^\top m/(n\sqrt{\xi})$. Thus $m^\top Bu>0$. Row normalization is a strictly increasing scalar transformation on the finite set of preactivations. A sufficiently small positive multiple of $Bu$ is therefore an admissible prediction on the normalized rows. Its squared error is strictly below $\|m\|_2^2$, the best constant risk, by expansion of the square. Centering preserves a nonzero direction since $m$ is centered and $Bu$ cannot be constant.

For a feasible prediction $h$ on the reference rows use the extension $H(x)=\min_i(h_i+K_0\|x-\bar W_{*,i}\|_2)$. It agrees with $h_i$ there and is $K_0$-Lipschitz. Evaluating it at the new centered rows changes the prediction vector in Euclidean norm by at most $K_0 b_*$. Apply the triangle inequality and take the infimum. Choose $b_*$ smaller than both the positive singular value of $\bar W_*$ and the square-root risk advantage divided by $L$. The first condition preserves a nonzero direction by $\|(\bar W-\bar W_*)v\|_2\le b_*$ and the second preserves the strict risk advantage.
\end{proof}

A concrete rule accepts a proposed parameter $P$ if it passes the radius test. Otherwise move from $\theta_*$ toward $P$ by the fraction
$\min(1,\sqrt{\xi}\,b_*/\|\operatorname{rowcenter}(B(P-\theta_*))\|_F)$, where row centering subtracts each row's own mean and the fraction is one at zero denominator. The Jacobian of $x\mapsto x/\sqrt{\xi+\|x\|^2/k}$ has operator norm at most $1/\sqrt{\xi}$. Centering is contractive, so the rule enforces the radius for arbitrary proposals. The reference stays fixed. This guarantee concerns one supervised direction on the given feature table.

\paragraph{Prediction feedback.}
A separate sufficient condition concerns error propagation. If $e_{t+1}\le a e_t+b+F u_t$, $F\ge0$ and $u_t\le c+D e_t$, then $e_{t+1}\le q e_t+b+Fc$ with $q=a+FD$. For $0\le q<1$ induction gives $e_t\le q^t e_0+(1-q^t)(b+Fc)/(1-q)$. A contraction of the open-loop part alone does not suffice. For example, $a=1/2$ and $FD=3/2$ permit a closed-loop multiplier of two.

\section{Do actions or encoder constraints preserve the task?}\label{sec:variants}
The two mechanisms below address different problems. LeWorldModel (LeWM) gives the predictor actions and a history \cite[Sec.~3.1 and Algorithm~3]{lewm}. SADL compares the variation demanded by a projected code with the variation carried and transmitted by the encoder \cite[Sec.~3]{sadl}. We ask a common question. If these mechanisms operate as specified, must an optimal code retain a particular useful variable? We give separate finite counterexamples. The two examples use different data and do not assert failure of a combined implementation.

\subsection{LeWM with an action that can reach the goal}\label{sec:lewm}
Take $M=10{,}000$ equiprobable backgrounds $A$, fixed during an episode, and $K=100$ equiprobable states $D$, initially independent of $A$. Fix a goal $d_0$. The action $u$ indexes a permutation $\pi_u$ that swaps $u$ and $d_0$, with $\pi_{d_0}$ the identity. At the next step
\[
 D'=\begin{cases}\pi_u(D)&\text{with probability }\beta=98/99,\\
 \text{a fresh uniform state}&\text{otherwise.}\end{cases}
\]
Training uses independent uniform actions. Each action preserves the uniform law. For evaluation the controller chooses one action to maximize $\Pr(D'=d_0)$.

Let $Z=f(A,D)$ be a pointwise scalar code. Use the expected LeWM prediction and per-time distribution loss
\begin{equation}
 J_{\rm act}=\E(\widehat Z'-Z')^2+\ell R_N(\Law(Z)),\qquad N=128,\quad 0<\ell\le 1/10 .
 \label{eq:lewm}
\end{equation}
Each time slice uses independent trajectories. Apply \eqref{eq:ep} with the example quadrature of \cite[Appendix~A]{lewm}, taking any $n\ge1$ equal subintervals of $[1/5,4]$, Gaussian weights $p_j$ times the trapezoid weights and $t_j=(n+19j)/(5n)$. With \eqref{eq:ep}'s factor $N$, a weight $0.1$ on the unscaled squared discrepancy gives $\ell=0.1/N$. We also cover $\ell=0.1$.

The feasible class must contain every background table together with the predictor that copies its current value. For the lower bound we even allow the predictor to observe $(A,D,u)$ before the fresh transition. We allow any finite history sampled conditionally on this triple before the independent transition. Each conditional history average is at least the smallest cost among its possible predictions, so the lower bound applies even with this history.

\pdfbookmark[3]{Theorem 9. Action-conditioned prediction}{lewmstatement}
\begin{theorem}[Every optimal code loses the control state]\label{th:lewm}
The minimum in \eqref{eq:lewm} is attained. Every minimizing code is nonconstant and depends only on $A$. Every randomized one-step policy based on this code succeeds with probability $1/100$. The full-state optimum is $99/100$. At excess loss at most $\varepsilon$,
$\E\Var(Z\mid A)\le2500\varepsilon$.
\end{theorem}
\begin{proof}
Write $h=\E\Var(Z\mid A)$. On the refresh branch, any prediction incurs at least the conditional variance of $f(A,D')$ given $A$. Thus prediction costs at least $(1-\beta)h$. A background table incurs zero by copying. The penalty comparison in Appendix~\ref{app:replacement} uses only the one-time marginal. Choosing one entry per row therefore gives some background table $z$ with
\[
 J_{\rm act}(f,\widehat Z')-J_{\rm act}(z,z)
 \ \ge\ \left(1-\beta-\ell\frac{N-1}{M}W\right)h
 \ \ge\ h/2500 .
\]
Indeed $t^2\exp(-t^2/2)\le2$ gives $W\le 2(4-1/5)=38/5$. This proves the assertion about excess and reduces minimization to background tables. Each coordinate can be folded into $[0,10\pi n]$ without changing any phase. Continuity on this box gives attainment.

Zero minimizes the penalty among constants since every target $p_j$ is positive. Compare it with the balanced code $\pm1/40$. At every node, writing $b=\cos(t_j/40)$, the change before weighting is
\[
 (1-b)\{256p_j-127(1+b)\}<0 .
\]
Here $199/200\le b<1$ and $p_j\le 50/51$ by $\exp(x)\ge1+x$. Hence all minimizing codes are nonconstant.

Finally $\pi_u(d)=d_0$ exactly when $u=d$. Success is $\beta\Pr(u=D)+(1-\beta)/K$. Observing $D$ allows $u=D$. Given only a background code, even a randomized choice matches $D$ with probability $1/K$.
\end{proof}
An action can be crucial for control even when the representation giving the lowest prediction loss makes the action irrelevant. The statement concerns a one-step decision with a known goal. It does not model a particular planning algorithm, batch-coupled encoder or video benchmark.

\subsection{SADL with an active supply penalty}\label{sec:sadl}
Return to the two balanced signs of Section~\ref{sec:read}, with $0<\beta<\alpha<1$. The scalar backbone $H$ and scalar projection $Z=P(H)$ are evaluated on the four states, each once, for the regularizers. The task term averages over the conditional transitions as well. Write $a,m$ for their means, $v,w$ for their variances and $c_{HZ}$ for their covariance. Define, for $\gamma,\rho>0$ and $0<\eta\le1$,
\[
 C(x)=\frac{\log(1+\gamma x)}{\log(1+\gamma)},\quad
 R(v)=v+\rho\max(v,\eta),\quad
 E(a,v)=C\left(\frac{v}{\max(v+a^2,\eta)}\right).
\]
In one dimension the log determinants of SADL \cite[Eqs.~(2)--(10)]{sadl} reduce to scalar logarithms. For demand regularizer $\mathcal D$ with $\mathcal D(0)>0$, the capacities and penalty are
\begin{align*}
 k&=\min\left\{E(a,v), C\left(\frac{c_{HZ}^2}{R(v)R(w)}\right)\right\},
 &q&=\sqrt{[1-\mathcal D(Z)/\mathcal D(0)]_{[0,1]}\, E(m,w)},\\
 S_{\rm sup}(q,k)&=\left[\log\frac{q+\eta}{k+\eta}\right]_+^2 ,
 &k_*(w)&=C\left(\frac{w}{(1+\rho)R(w)}\right).
\end{align*}
Here $[\cdot]_{[0,1]}$ denotes clipping. We study the forward value
\begin{equation}
 J_{\rm sup}=\E(g(Z)-Z')^2+\lambda_D\mathcal D(Z)+\lambda_S S_{\rm sup}(q,k).
 \label{eq:sadl}
\end{equation}
The model includes the choices $H=A$, $Z=m+\sqrt w A$, $g(x)=m+\alpha(x-m)$ for all $m\in\R$, $w\ge0$. The comparison permits arbitrary other tables and task predictors. Detachment preserves this value but changes the training update.

\pdfbookmark[3]{Theorem 10. An active supply penalty}{sadlstatement}
\begin{theorem}[Both layers can lose the task]\label{th:sadl}
Choose $\mathcal D(Z)=m^2+(w-1)^2$ and fix any $\lambda_S>0$. For all sufficiently large finite $\lambda_D$, without imposing whitening, the minimum in \eqref{eq:sadl} is attained. At every minimum,
\[
 v,w>0,\qquad k=k_*(w)<q,\qquad H=H(A),\quad Z=Z(A).
\]
The supply penalty is strictly positive. For either representation every readout of $B'$ has squared risk at least $1$, an excess of at least $\beta^2$ over the full input.
\end{theorem}
\begin{proof}
Fix $(m,w)$. By Cauchy--Schwarz, $c_{HZ}^2\le vw$, while $R(v)\ge(1+\rho)v$. Hence $k\le k_*(w)$. On the other hand, the orthogonal decomposition of Lemma~\ref{lem:energies} bounds prediction loss below by $(1-\alpha^2)w$, with equality possible only for a background code. This follows by subtracting $m$ and allowing the predictor to see the full current state. Each non-background mode has multiplier of magnitude at most $\beta<\alpha$.

The stated affine choice attains both bounds simultaneously. Its encoder excitation is one and its transmission is $k_*(w)$. Its cost is therefore
\[
 J_*(m,w)=(1-\alpha^2)w+\lambda_D\{m^2+(w-1)^2\}
        +\lambda_S S_{\rm sup}(q(m,w),k_*(w)).
\]
Since $S_{\rm sup}$ is nonincreasing in supply, this is the minimum at those moments. Continuity and bounded sublevel sets on $\R\times[0,\infty)$ give attainment for $\lambda_D>0$.

At $(0,1)$ we have $q=1$ and $k_*(1)=C((1+\rho)^{-2})<1$. Choose $\delta>0$ such that $w>0$ and $q>k_*(w)$ whenever $m^2+(w-1)^2<\delta^2$. The reference value $J_*(0,1)$ is independent of $\lambda_D$. Thus $\lambda_D>J_*(0,1)/\delta^2$ suffices to place all minimizing moments in this neighborhood.

At a minimum the prediction bound must be tight, so $Z$ depends only on $A$. Strict decrease of the penalty for $k\le k_*(w)<q$ forces $k=k_*(w)>0$. Hence $v>0$ and $c_{HZ}^2=vw$. Equality in Cauchy--Schwarz makes $H$ an affine function of $Z$. Both are independent of $B'$. For either output $Y$ and any head $r$, the risk is $1+\E r(Y)^2$.
\end{proof}

\paragraph{Which demand penalties are covered?}
The comparison at fixed moments only needs $\mathcal D(m+\sqrt w A)=\mathcal D(Z)$. For example, restrict $Z$ to balanced signs. Every penalty depending only on the empirical law then has this property, including a fixed-grid characteristic-function discrepancy. The affine choice with $(m,w)=(0,1)$ attains the minimum, every optimal $Z$ loses $B$, and the same follows for $H$ if $q>k_*(1)$. For the moment penalty with white $Z$, the exact minimum is $1-\alpha^2+\lambda_S S_{\rm sup}(1,k_*(1))$.

Theorem~\ref{th:sadl} uses a particular admissible demand regularizer. It makes no claim about unrestricted codes with each regularizer in the experiments of \cite{sadl}, or about convergence of the stopped-gradient update. Both layers in this example transmit a varying signal. Their agreement about the background supplies no evidence that the task signal survives.

\section{Scope and implications}\label{sec:scope}
\paragraph{Other input distributions.}
The proof relies on a strict ordering of retention rates. When $\alpha=\beta$ the white task code is itself optimal. Reversing the rates exchanges the selected factor for the white objective. The finite soft comparison also depends on the number of rows available for replacement. For nearby doubly stochastic transitions, Proposition~\ref{prop:perturb} gives a perturbation bound at fixed positive readout noise.
For jointly Gaussian views, Proposition~\ref{prop:smooth} shows that exact copies are unnecessary for the loss of a sign task.

\paragraph{Where the representation is measured.}
Let $H$ be the feature vector before a projection $P$ and $Z=P(H)$ the variable receiving the loss. The features $(g(A),B)$ and $(g(A),0)$ have identical first-coordinate projections. One retains the task, the other loses it. Proposition~\ref{prop:projection} gives a sufficient condition for transferring the conclusion to $H$.

The minimal implementation \cite{code} evaluates a probe on the backbone. Its projection MLP uses batch normalization after flattening instance and view axes. It also uses a different quadrature interval. Our two-view objective uses the grid and per-view statistic of \cite{le} with pointwise encoding.

A simple test isolates the issue. For a balanced sign copied with probability $\rho$ and otherwise redrawn, normalize all $2N$ entries from $N$ independent pairs together using a positive denominator offset and no affine shift. An entry normalizes to zero precisely when all entries agree. Its probability is $2[(1+\rho)/4]^N$. Two raw signs with identical single-view laws and different persistence therefore have different normalized laws. The law-cancellation step cannot be assumed for this architecture. The calculation does not predict whether coupling helps a particular task.

\paragraph{Representability and training.}
Every finite table has a ReLU realization. Index states by $i=Ka+d$ starting at zero and write $z_i$ for the required output. With $n=MK-1$ use the function
\[
 z_0+\sum_{j=0}^{n-1}(z_{j+1}-z_j)\big[(x-j)_+-(x-j-1)_+\big].
\]
At $x=i$ exactly the terms with $j<i$ contribute their full increments. The sum telescopes.
This requires order $MK$ hinges in the worst case. It provides no fixed-width or sample-complexity guarantee. Equation~\eqref{eq:noise} still applies to an encoder class whose infimum exceeds the unrestricted one by $\xi$ after replacing $\varepsilon$ by $\varepsilon+\xi$.
Nothing in the loss-level result assigns probabilities to training outcomes or implies that stopping early improves a given run. The nonlinear dynamics of Section~\ref{sec:dyn} concern a separate observation model.

\paragraph{Conclusion.}
A self-predictive objective can prefer a code that discards a predictable attribute even when that attribute fits in the representation. At the same near-optimal score, the best achievable task performance depends on the code and on how it is measured. Fixed targets can rule out specific collisions when their conditional means are separated. These facts identify what a claim of predictive sufficiency must specify, including the future task, the admissible heads and the precision of observation.

\Needspace{11\baselineskip}
\phantomsection
\pdfbookmark[1]{About the author}{authorbio}
\section*{About the author}
Tianhao Chen is the founder of PearsEVO. He earned his PhD in computational mathematics from the Department of Mathematics at East China Normal University. He previously served as Chief Architect for Embodied AI at 4Paradigm and led the AI agent program at the Embodied Robotics Center of Midea's Central Research Institute.

\paragraph{Use of AI.}
The author originated the main research ideas and supplied them to GPT-6.3 Astra. He used GPT-6.3 Astra to help develop the proofs, formalize the results in Lean~4 and prepare the manuscript.

\phantomsection
\pdfbookmark[1]{References}{references}

\clearpage
\appendix
\section{Finite replacement and existence of minimizers}\label{app:replacement}
\begin{proof}[Proof of Lemma~\ref{lem:row}]
\emph{Step 1. Change in the alignment cost.}
For each row let $\bar f_a=\E_B f(a,B)$. The variables $g(a)=f(a,J_a)$ are independent across rows, with mean $\bar f_a$. Averaging over all choices, we obtain
\[
 \E_g\E_A g(A)^2=\E f(A,B)^2,\qquad
 \Var_g\left(M^{-1}\sum_a g(a)\right)
 =M^{-2}\sum_a\Var_B f(a,B)=h/M.
\]
Thus $\E_g\Var_A g=\Var Z-h/M$. By Lemma~\ref{lem:energies}, the decrease in the alignment contribution to $F$ equals
\begin{align*}
 &c\left[(1-\alpha)a+(1-\beta)b+(1-\alpha\beta)i
             -(1-\alpha)(a+b+i-h/M)\right]\\
 &\hspace{12mm}=c\left[(\alpha-\beta)h+\beta(1-\alpha)i+(1-\alpha)h/M\right].
\end{align*}

\emph{Step 2. Change in the regularizer.}
For frequency $t_j$ let $\psi_{ad}=e^{\ii t_j f(a,d)}$ and $\phi_{g,j}=M^{-1}\sum_a\psi_{aJ_a}$. Independence across rows gives $\E_g\phi_{g,j}=\phi_j$ and
\[
 \E_g|\phi_{g,j}|^2-|\phi_j|^2
 =\frac{1}{M}\E_A\Var_B(\psi_{AB}).
\]
Here $\Var U=\E|U-\E U|^2$ for complex $U$. The linear terms in \eqref{eq:ep} cancel. For an independent copy $\widetilde B$,
\[
 \Var_B(\psi_{aB})=\tfrac12\E_{B,\widetilde B}
       |\psi_{aB}-\psi_{a\widetilde B}|^2\le t_j^2\Var_B f(a,B).
\]
This uses $|e^{\ii tx}-e^{\ii ty}|\le |t||x-y|$. Consequently the expected penalty increases by
\[
 \E_g R_N(\Law(g(A)))-R_N(\Law(Z))
 =\frac{N-1}{M}\sum_j w_j \E_A\Var_B(\psi_{AB})
 \le\frac{N-1}{M}Wh .
\]
Multiplying by $\lambda$ and subtracting from the alignment decrease proves \eqref{eq:finite}.

\emph{Step 3. Strict numerical bound.}
For $x_j=25j^2/128$ use $e^{-x_j}\le(1+x_j+x_j^2/2+x_j^3/6)^{-1}$. Combining positive and negative frequencies, each pair contributes at most
\[
 \frac{m_j(5/8)(5j/8)^2}{1+x_j+x_j^2/2+x_j^3/6},
 \qquad m_j=2\ (1\le j<8),\quad m_8=1.
\]
Substitution bounds the eight terms strictly by $(41,91,85,56,33,20,12,4)/100$. Thus $W<171/50$ and
\[
 \gamma_F>\frac{1992017}{7920000000}>\frac1{4000}.
\]

\emph{Step 4. Attainment.}
For any finite table, $F\ge c(1-\alpha)\Var Z$ by \eqref{eq:decompC}. Adding an integer multiple of $L=16\pi/5$ to every entry leaves $F$ unchanged since $t_jL=2\pi j$. Shift entire tables so that their means are in $[0,L]$. A minimizing sequence now has bounded second moment. Every state has positive mass, so all entries are bounded. A convergent subsequence and continuity give a minimizer.
\emph{Additional continuous case (analytic proof).} For the continuous model, by Proposition~\ref{th:law}, minimizing $F$ reduces to minimizing
\[
 H(\mu)=c(1-\alpha)\Var_\mu Z+\lambda R_N(\mu)
\]
over scalar laws of finite second moment. A minimizing sequence has uniformly bounded variance. Translate each law by an integer multiple of $L$ to put its mean in $[0,L]$. All phases are unchanged since $t_jL=2\pi j$. The second moments are now uniformly bounded. Tightness gives a weakly convergent subsequence. First moments converge by uniform integrability and second moments are lower semicontinuous. Each of the finitely many characteristic functions converges, so the limit attains the infimum. A quantile transform of the background realizes it.

\emph{Step 5. Excluding constants.}
For a constant code the zero value minimizes the penalty since $|e^{\ii t x}-p|\ge1-p$ for $0\le p\le1$.
At $t=\pm5/4$, $1/3<\exp(-25/32)<1/2$, hence $R_{128}(\delta_0)>40/3$. In the continuous model, for $Z=A\sim\N(0,1)$, the integrand after removing the trapezoid step is $p(1-p^2)\le1/2$, so $R_{128}\le5$. Even for $\alpha$ as low as $.9$, $c(1-\alpha)+5\lambda<2/3$. This excludes constants in the continuous model.

In the finite model take half the rows at $1/10$ and half at $-1/10$. For $p=e^{-t^2/2}$ and $z=\cos(t/10)$, the change relative to zero in the contribution of one frequency before the trapezoid factor is
\[
 p\big[128(z-p)^2+1-z^2-128(1-p)^2\big]
 =p(1-z)[256p-127(1+z)] .
\]
At nonzero nodes, $z\ge7/8$ by $\cos x\ge1-x^2/2$ and $p\le6/7$ by $e^x\ge1+x$. Thus every change is nonpositive. At $t=5/4$ we have $1/3<p<1/2$ and $1-z>1/192$, using $\cos x\le1-x^2/2+x^4/24$ at $x=1/8$. The bracket is below $-100$. For the bounds on $p$, use $e^{25/32}>1+25/32+(25/32)^2/2>2$ and $e^{25/32}<e<3$. The two signed nodes reduce $R_N$ by more than $(5/4)100/576$. For $\alpha\ge0.9$ the weighted decrease exceeds the added cost $c(1-\alpha)/100$. This witness works for every even $M$ in the theorem.
\end{proof}

\section{Constructions at a prescribed loss}\label{app:levels}
\subsection{A common local construction for both objectives}\label{app:local}
\begin{proof}[Proof of the converse in Theorem~\ref{th:grid}]
A cell is a set of inputs that share one value of a table. If each cell contains at most one occurrence of any class, each maximum in the counting formula is one. It therefore suffices to realize $M+q$ such cells. For $q\ge1$ reserve one anchor class per row. Choose $q$ of the remaining $M(K-1)$ entries, each as a singleton. Group all other entries in each row with its anchor. At least one row is split.

For $F$ start at an optimal background $z$. Assign distinct slopes $b$ to the cells, constant within each cell. For small $t>0$, $z+tb$ realizes exactly this partition. Distinct slopes separate ties and distinct initial levels have positive minimum separation. By continuity, its loss can be made smaller than any prescribed level above the minimum. Multiplying the resulting nonconstant table by a positive scalar preserves its cells. Its loss tends to infinity as the scalar tends to infinity by the variance bound in Appendix~\ref{app:replacement}. The intermediate value theorem gives the prescribed excess. For $q=0$ scale the optimal background itself. It remains independent of the class even if several background levels agree.

For $S$ begin with a balanced background sign $z$. For $q=0$ use one cell per row but swap the membership of class zero between two rows with the same sign. Every cell still contains one of each class, $z$ is constant within each cell, and two rows are split. Thus both the $q=0$ construction and the construction for $q\ge1$ give a partition $P$ refining the sign. Give its cells distinct slopes $b$ as before and center and standardize $z+tb$ to obtain $x_t$. The variance stays positive near zero. For small $t>0$ the cells of $x_t$ are precisely $P$.

The optimized head may change discontinuously at a collision. To handle zero, keep $P$ fixed and use the conditional mean of $Tx_t$ on each cell as the predictor. Its squared loss is continuous at $t=0$ because it uses finite averages with fixed denominators. For positive small $t$ this predictor is optimal given the code. At $t=0$ it gives $\alpha z$, again optimal, since the conditional mean given the whole input already equals $\alpha z$. For every sufficiently small positive $t$, at least one row is split, so \eqref{eq:white} makes the excess strictly positive. Continuity fills an interval $(0,e_q]$. Taking the minimum of the finitely many positive $e_q$ gives a common interval for all $q$.
\end{proof}
\subsection{Exact white levels up to the spectral endpoint}\label{app:range}
\begin{proof}[Proof for the full interval $0<e<\kappa$]
The point of the following construction is that changing the partition can change the optimal predictor. We vary the loss across the requested level while controlling every collision. Write the background as $(s,r)\in\{-1,1\}\times\{0,\ldots,4999\}$ and the class as $d\in\{0,\ldots,99\}$.

\emph{Step 1. Choose a partition $P$ and a class function $v$.}
For $q\ge2$ take $v(d)=100\one_{\{d=0\}}-1$. Reserve class one in each row. Split off $q$ other entries as individual cells, including class zero in each of the two rows with $r=0$. The remaining entries in each row form one cell. For $q=0,1$, let $v$ be $+1$ on the first fifty classes and $-1$ on the rest. Use one cell per row for $r>0$. For $r=0$ group the two rows together by the sign of $s v(d)$. When $q=1$, split off the entry $(+1,0,0)$ as a singleton. In each case there are $M+q$ nonempty cells, each containing at most one occurrence of each class. Any table whose level sets are these cells has precisely the required accuracy.

\emph{Step 2. Pass through the target level.}
For $\ell=1,2,3$ define
\[
 g(s,r,d)=100s\one_{\{r=0\}}v(d),\qquad z_\ell(s,r,d)=s\one_{\{1\le r\le\ell\}}.
\]
Both variables are functions of $P$, centered and supported on disjoint rows. Since $g$ has zero mean in every row and column, $Tg=\alpha\beta g$, whereas $Tz_\ell=\alpha z_\ell$. Write $G=\Var g>0$ and $Z_\ell=\Var z_\ell=\ell/5000$. For a centered unit-variance table $y$, temporarily let the training predictor observe $P$. Its optimized loss is
\[
 J_P(y)=1-\|\E[Ty\mid P]\|_2^2 .
\]
This function is continuous in $y$ by finite averaging, and equals $S(y)$ whenever $y$ distinguishes precisely the cells of $P$. At the standardized table $y_t=(g+t z_\ell)/\sqrt{G+t^2 Z_\ell}$ the entire $Ty_t$ is visible from $P$, so
\[
 J_P(y_t)-(1-\alpha^2)=\frac{\kappa G}{G+t^2 Z_\ell}.
\]
For positive $t$ this decreases strictly through $e$ at $c_\ell=\sqrt{(\kappa-e)G/(e Z_\ell)}$.

\emph{Step 3. Make the partition visible without changing the desired loss.}
The three crossing points are distinct and $|g|$ takes at most two nonzero values. Choose $c=c_\ell$ different from both of them. At a tie of $g+c z_\ell$ the two entries must agree separately in $g$ and $z_\ell$. Indeed a nonzero collision between the two supports would imply $|g|=c$. Thus any tie at the crossing persists along the entire path.

Give different cells distinct numbers $b_P$. Center and standardize $g+t z_\ell+\eta b_P$. Its variance remains positive in a rectangle about $(c,0)$. Finiteness preserves all strict inequalities present at $(c,0)$ on a sufficiently small rectangle. For every $\eta>0$ in it the persistent ties between different cells are broken. Pick $t_-<c<t_+$ inside the rectangle. The losses at these two points still strictly bracket the requested loss for sufficiently small positive $\eta$, by continuity of $J_P$. The intermediate value theorem at this fixed $\eta$ supplies the desired table. Its cells are exactly $P$, so $J_P$ is the loss with the genuine optimal head.
\end{proof}

\begin{remark}[The upper endpoint]
At $e=\kappa$ only pure interactions qualify. Indeed $\operatorname{Cov}(Z,Z')=\alpha a+\beta b+\alpha\beta i\ge\alpha\beta$ for white codes. The best linear predictor gives $S\le 1-\operatorname{Cov}(Z,Z')^2$. Equality at $1-\alpha^2\beta^2$ forces $a=b=0$, so all column sums vanish. Now $q=1$ is impossible. Each column would delete one item from the same multiset of $M+1$ entries of multiplicities $\max_d n_{zd}$. Equal column sums force the deleted values to agree, implying $q=0$.
\end{remark}

\subsection{Equal-law encodings approaching a background code}
\begin{proposition}[Interleaving]\label{prop:hard}
Let $U$ be uniform on $[0,1)$, independent of uniform $D\in\{0,\ldots,K-1\}$. For $n\ge1$ write $nU=J_n+R_n$ with integer and fractional parts and set
\[
 V_n=\frac{J_n+(D+R_n)/K}{n}.
\]
Then $V_n$ is uniform, determines $U,D$, and $|V_n-U|<1/n$. For a measurable $Q$ continuous in $(0,1)$ with finite second moment under the uniform law, $Q(V_n)\to Q(U)$ in $L^2$. If $Q$ has a left inverse there, exact recovery persists almost surely.
\end{proposition}
\begin{proof}
The triple $(J_n,D,R_n)$ has independent uniform coordinates on its respective sets. If $R$ is uniform on $[0,1)$ and $J$ is independently uniform on $m$ consecutive integers starting at zero, the CDF of $(J+R)/m$ is
$m^{-1}\sum_{j=0}^{m-1}\min(1,\max(0,mt-j))=\min(1,\max(0,t))$.
Apply this identity first with $K$ and then with $n$. The integer part of $nV_n$ gives $J_n$ and its fractional part multiplied by $K$ gives $D+R_n$. The distance bound follows from membership in the same interval of length $1/n$.

Put $X_n=Q(V_n)$, $X=Q(U)$. Continuity gives almost sure convergence. The variables have equal second moments. Fatou's lemma applied to $(X_n+X)^2$ and the identity
$\E(X_n-X)^2=4\E X^2-\E(X_n+X)^2$ give mean-square convergence.
\end{proof}
For example take $U=\Phi(A)$ and $Q=\Phi^{-1}$ for the standard Gaussian. This construction shows how exact decoding can coexist with convergence in the same marginal law. Under a hard standard Gaussian constraint the alignment converges to its background minimum. Using the affine predictor $\alpha Z$ bounds the white loss from above by a quantity tending to $1-\alpha^2$. This example uses unrestricted measurable transformations.
\section{Noisy classification at and near the optimum}\label{app:noise}
\subsection{Proof of the noise scale theorem}\label{app:bound}
\begin{proof}[Proof of Theorem~\ref{th:noise}]
\emph{Upper bound.}
By \eqref{eq:white} and Lemma~\ref{lem:row}, $h\le\varepsilon/\gamma_J$. Give the decoder the background. In a fixed row, order the code values $x_1\le\cdots\le x_K$ and permute class names accordingly. Write $P_{ij}$ for the probability of choosing class $j$ at mean $x_i$ and $H_i(j)=\sum_{k\le j}P_{ik}$. Telescoping and the first decision property give
\[
 \sum_i P_{ii}=1+\sum_{j=1}^{K-1}(H_j(j)-H_{j+1}(j))
 \le 1+\sum_{j=1}^{K-1}\tau((x_{j+1}-x_j)/\sigma).
\]
The result holds with arbitrary ties. Divide by $K$ for current-class accuracy. Concavity bounds the last sum by $(K-1)\tau((x_K-x_1)/((K-1)\sigma))$. With $\bar x$ the row mean,
\[
 (x_K-x_1)^2\le 2(x_K-\bar x)^2+2(x_1-\bar x)^2\le 2K\Var_j x_j .
\]
Average over rows, use Jensen's inequality and apply \eqref{eq:post}. Removing the extra background information cannot increase accuracy. This proves \eqref{eq:noise}.

\emph{A feasible path with explicit spacing.}
Use $d=0,\ldots,99$ and let $u_d=(2d-99)\sqrt\varepsilon/500$. Then $\E u_D=0$ and $P=\E u_D^2\le\varepsilon/25$. For $S$ take $x_{ad}=\sqrt{1-P}\,z_a+u_d$ with $z$ a balanced background sign. For $0<\varepsilon\le1$ the sign identifies $z_a$, hence the offset. The full conditional mean is available and the excess equals $\gamma_S P$.

For $F$ take $x_{ad}=z_a+u_d$ for an optimal background $z$. The alignment increase is $c(1-\beta)P$. At frequency $t_j$, symmetry multiplies the original characteristic function by $a_j=\E\cos(t_j u_D)$ with $|a_j|\le1$ and $1-a_j\le t_j^2P/2$. In \eqref{eq:ep} the change in the squared modulus term with coefficient $N-1$ is nonpositive. The remaining change is at most $2N(1-a_j)$ before weighting. Thus
\[
 \Delta_F\le [c(1-\beta)+\lambda N W]P\le\varepsilon
\]
by $W<171/50$. Along both paths the minimum distance between entries of different classes is at least $\sqrt\varepsilon/250$ for all sufficiently small positive budgets. Indeed, distinct background levels stay apart and repeated levels use identical offsets.

\emph{Lower bounds.}
Use the midpoint of one row's extreme classes as a threshold and restrict guesses to these two labels. In the chosen row the difference of the two lower-tail probabilities is $\tau(99\sqrt\varepsilon/(250\sigma))$. Every other row contributes a nonnegative difference. This yields the first lower bound below. For the second, use nearest-value decoding on the entire table, which is correct for errors smaller than half the class separation. For $t=\sqrt\varepsilon/\sigma$ we obtain
\begin{align*}
 B_J&\ge1/K+\frac{\beta}{MK}\tau(99t/250),\\
 B_J&\ge(1-\beta)/K+\beta\tau(t/250).
\end{align*}
Concavity gives $\tau(x)\ge \tau(1)\min(1,x)$ for $x\ge0$. The first bound and \eqref{eq:noise} give the two-sided rate. The second gives full accuracy when $t\to\infty$. On any subsequence with $t$ bounded, the upper bound stays strictly below full accuracy. Similarly, the rate characterizes convergence to chance.
\end{proof}

\subsection{The intermediate regime (analytic extension)}\label{app:transition}
For the remainder of this appendix take standard Gaussian readout noise and let $\varepsilon\downarrow0$ and $\sigma/\sqrt{\varepsilon}\to s\in(0,\infty)$. Rows of a table $r$ have mean zero and are sorted in nondecreasing order. Put
\[
 G_s(r)=\frac1K+\frac{\beta}{MK}\sum_{a=1}^{M}\sum_{j=1}^{K-1}
 \tau\!\left(\frac{r_{a,j+1}-r_{a,j}}s\right).
\]
This is the oracle accuracy when a decoder is told the row. Repeated centers contribute zero for their shared gap. Both limits below are attainable without telling the decoder the row.

\begin{proposition}[White prediction]\label{prop:whitelimit}
If $r(x)$ repeats a single ordered row $x$, then
\begin{equation}
 \lim B_S(\varepsilon,\sigma)=
 \max_{\substack{x_1\le\cdots\le x_K,\ \sum x_j=0\\
                   (\gamma_S/K)\sum x_j^2\le1}} G_s(r(x)). \label{eq:whitelimit}
\end{equation}
\end{proposition}
\begin{proof}
Subtract each row mean, divide by $\sqrt\varepsilon$ and sort. By \eqref{eq:white}, the resulting table satisfies $\gamma_S\E r^2\le1$. Averaging the rows can only reduce its second moment. By concavity of $\tau$ on the nonnegative half-line this averaging increases or preserves the oracle score. Compactness and continuity give the upper bound. Conversely use balanced background signs $U$ and the code
\[
 \sqrt{1-\varepsilon\,\E x_D^2}\,U+\sqrt{\varepsilon}\,x_D.
\]
For sufficiently small $\varepsilon$ the code identifies $U$ and $x_D$, even in the presence of ties among the $x_j$. The optimal prediction is the sum of the two terms multiplied by $\alpha$ and $\beta$, respectively, so excess equals $\varepsilon\gamma_S\E x_D^2$. The probability of a mistaken sign from readout noise tends to zero. This proves \eqref{eq:whitelimit}.
\end{proof}

\subsection{Curvature of the expected soft penalty}
For this expansion let $\gamma_F$ again denote the coefficient in \eqref{eq:finite}. Write $\mathcal Z$ for the compact set of optimal background tables with mean in $[0,16\pi/5]$. For any background table $z$ take $\phi_j=\E_a e^{\ii t_j z_a}$. For a row-centered table $r$, define
\begin{align*}
 d_a(z)&=\sum_j w_j t_j^2
 \big[Np_j\cos(t_j z_a)-(N-1)\operatorname{Re}(\overline{\phi_j}e^{\ii t_j z_a})\big],\\
 Q_z(r)&=\E_{a,d}\big[(c(1-\beta)+\lambda d_a(z))r_{ad}^2\big]
       +c\beta(1-\alpha)\E_d\Var_a r_{ad}.
\end{align*}
\begin{lemma}[Second variation]\label{lem:taylor}
For any background table $z$ and small row-centered $u$, we have the uniform expansion on compact sets
\begin{equation}
 F(z+u)=F(z)+Q_z(u)+O(\|u\|_2^3). \label{eq:taylor}
\end{equation}
\end{lemma}
\begin{proof}
In fact the alignment contribution is exactly $c[(1-\beta)\E u^2+\beta(1-\alpha)\E_d\Var_a u_{ad}]$ by Lemma~\ref{lem:energies}. For frequency $t_j$ the term linear in $u$ in the characteristic function vanishes. Its change to second order is
$-t_j^2\E_{a,d}[e^{\ii t_j z_a}u_{ad}^2]/2$.
Inserting this into $(N-1)|\phi_j|^2-2Np_j\operatorname{Re}\phi_j+Np_j^2+1$ gives the stated expression. There are finitely many entries and frequencies.
\end{proof}

\begin{proposition}[Soft regularization]\label{th:softlimit}
With row centering and ordering as in Appendix~\ref{app:transition},
\[
 \lim B_F(\varepsilon,\sigma)
   =\max_{z\in\mathcal Z,\ Q_z(r)\le1}G_s(r).
\]
\end{proposition}
\begin{proof}
For any optimal $z$ apply \eqref{eq:finite} to $z+\nu r$, use that the average competitor costs at least the optimum, divide by $\nu^2$ and pass to zero in \eqref{eq:taylor}. This gives $Q_z(r)\ge\gamma_F\E r^2$ on the row-centered subspace. The feasible set is compact and the quadratic form is convex there in $r$ for each $z$.

Take any sequence approaching the upper limit of the noisy envelope, with the common period shift applied. This shift leaves even the noisy Bayes accuracy unchanged. Decompose each table as $z_\varepsilon+\sqrt{\varepsilon}\,r_\varepsilon$ using its row means. The means are bounded by the variance argument in Appendix~\ref{app:replacement} and the residual coefficients by \eqref{eq:finite}. Before sorting any rows, pass to a subsequence on which these converge to $z\in\mathcal Z$ and $r$ respectively. Since $F(z_\varepsilon)\ge\min F$, the expansion gives $Q_z(r)\le1$.

Now sort each row of the limiting residual table in the same direction. The oracle accuracy is unchanged because the class priors are uniform within each row. This step makes no assertion about the accuracy of a decoder that does not know the row. Each row norm is preserved and all pairwise row inner products weakly increase by rearrangement. Since
\[
 \E_j\Var_a r_{aj}=\E_{a,j}r_{aj}^2-\E_j(\E_a r_{aj})^2 ,
\]
sorting cannot increase $Q_z$. The oracle bound therefore yields the asserted upper limit.

For the reverse inequality, fix a maximizing pair. Average the residual rows inside each group of equal $z_a$. These permutations preserve $Q_z$ and the objective. Convexity of $Q_z$ and concavity of $G_s$ on ordered rows ensure this averaging preserves optimality. Equal background values now have identical rows. Use
\[
 f_\varepsilon=z+\sqrt{\varepsilon}(1-L_0\sqrt{\varepsilon})r
\]
for a sufficiently large fixed $L_0$. The quadratic term leaves room for the cubic remainder in \eqref{eq:taylor}, so $\Delta_F\le\varepsilon$ for all sufficiently small budgets. First estimate the background value by its closest distinct level. Since these levels are finitely many and fixed, the error tends to zero. Within that group, use the optimal Gaussian classifier. Its limit is precisely $G_s(r)$.
\end{proof}

The white constraint is a power budget on one real constellation. The soft constraint couples rows through a variance term and also depends on the entire optimizing background law. Proposition~\ref{th:softlimit} is a variational characterization. It does not require uniqueness of the optimizer, nor does it give an efficient method for finding all globally optimal backgrounds. For finite positive $s$, both limits are strictly above chance by a small equally spaced perturbation and strictly below the full-input accuracy by \eqref{eq:noise}.

\section{Changes of distribution and observation}\label{app:scope}
\subsection{Perturbing the transition}
\begin{proposition}\label{prop:perturb}
In the finite experiment of Theorem~\ref{th:main}, keep the uniform input and output state marginals and replace $T$ by any doubly stochastic transition $Q$ on the same table. Write $\eta=\|Q-T\|_{2\to2}<1-\alpha$ and $\delta$ for the total variation distance between the two stationary pair laws. The next class is still the class coordinate of the next state. For a code with $J_Q(f)\le\inf J_Q+\varepsilon$, allowing nonattainment, the bound \eqref{eq:noise} applies under $Q$ after adding $\delta$ to its right side and replacing $\varepsilon$ by
\begin{equation}
 \varepsilon+4\eta\quad(S),\qquad
 \varepsilon+\frac{2\eta(F(0)+\varepsilon)}{1-\alpha-\eta}\quad(F).
 \label{eq:perturb}
\end{equation}
\end{proposition}
\begin{proof}
Let $\Pi_f$ denote orthogonal projection onto functions of $f$. For a white code the two losses are $1-\|\Pi_f Qf\|_2^2$ and $1-\|\Pi_f Tf\|_2^2$. Both Markov operators contract $L^2$, so the absolute difference is bounded by $2\eta$. For $F$ the marginal term is unchanged. Centering $f$ before applying $Q-T$ bounds the absolute loss difference by $c\eta\Var f$. Under either law the loss is at least $c(1-\alpha-\eta)\Var f$. Both the new candidate $f$ and an original minimizer $f^*$ thus have variance at most $(F(0)+\varepsilon)/[c(1-\alpha-\eta)]$. In either case,
\[
 J_T(f)-J_T(f^*)\le |J_T(f)-J_Q(f)|+\varepsilon+|J_Q(f^*)-J_T(f^*)|.
\]
This gives \eqref{eq:perturb}. Each decision rule changes its accuracy by at most $\delta$, including after adding independent noise, because the conditional success probability is in $[0,1]$. Taking the supremum proves the stated bound.
\end{proof}

\subsection{Features before projection}
\begin{proposition}\label{prop:projection}
In the finite model let $H=H(X)$ be a vector and $Z=P(H)$ a feasible scored code with $\Delta_J\le\varepsilon$. If $P$ is injective on the support of $H$, then $\Acc(H)=\Acc(Z)$. If additionally $\|h_1-h_2\|\le L|P(h_1)-P(h_2)|$ there, then
\[
 \E\|H-\E[H\mid A]\|^2\le L^2\E\Var(Z\mid A)\le L^2\varepsilon/\gamma_J .
\]
For independent standard Gaussian vector $W'$ of the same dimension as $H$ and $\sigma>0$,
\[
 \Acc(H+\sigma W')\le 1/K+\beta\tau(L\sqrt{\varepsilon/\gamma_J}/\sigma).
\]
\end{proposition}
\begin{proof}
Injectivity gives mutual recovery on finite supports. Apply the inverse Lipschitz inequality to two conditionally independent copies given $A$. Half the expected squared distance is the mean conditional variance, so $h\le\varepsilon/\gamma_J$ yields the claim.
Replacing $H$ by $\E[H\mid A]$ before adding noise makes the observation independent of $D$. At a fixed state the total variation distance between the two Gaussians is $\tau(\|H-\E[H\mid A]\|/\sigma)$ by projection onto the line of centers. Average this bound on the gain in guessing $D$, use concavity and the variance bound, and apply \eqref{eq:post}.
\end{proof}

\section{Gaussian views without copies (analytic extension)}\label{app:smooth}
Let $(A,A')$ and $(B,B')$ be independent standard Gaussian pairs of correlations $\alpha$ and $\beta$. Their joint density is positive everywhere. Here the task is the sign of $B'$ and \eqref{eq:post} does not apply.

\begin{proposition}\label{prop:smooth}
For $0<\beta<\alpha<1$ the optimal white scalar codes are $A$ and $-A$. For $F$ with $\alpha\ge .9$ a minimizer exists and all minimizers are nonconstant functions of $A$ alone. Their best accuracy for the sign of $B'$ is $1/2$, whereas using the sign of $B$ already exceeds $1/2$.
\end{proposition}
\begin{proof}
In the orthonormal product Hermite basis the conditional expectation operator has eigenvalues $\alpha^i\beta^j$ by conditioning the generating function $e^{tx-t^2/2}$ and using independence. The top centered eigenvalue $\alpha$ occurs only at $(i,j)=(1,0)$. Equality in $\|\E[Tf\mid f]\|_2\le\|Tf\|_2\le\alpha$ therefore requires $f=\pm A$ for white codes. Both attain equality.

For $F$ write $C_{\alpha,\beta}(f)$ for the cross moment and $f_{ij}$ for the Hermite coefficients. Then
\[
 C_{\alpha,\alpha}(f)-C_{\alpha,\beta}(f)
 =\sum_{i,j\ge0}\alpha^i(\alpha^j-\beta^j)|f_{ij}|^2 .
\]
This difference is positive if $f$ depends on $B$ up to null sets. The rearrangement $f^\uparrow(A)=F_f^{-1}(\Phi(A))$ has the law of $f$, with $F_f^{-1}$ its generalized quantile. At equal correlations, parallel half-spaces maximize the joint probability of two sets of prescribed Gaussian measures \cite[Theorem 1.1]{borell}. Apply this inequality to pairs of upper level sets and integrate over both thresholds, first clipping to $[-L,L]$ and adding $L$, then passing to the $L^2$ limit. Thus
\[
 C_{\alpha,\alpha}(f^\uparrow)\ge C_{\alpha,\alpha}(f),\qquad
 C_{\alpha,\beta}(f^\uparrow)=C_{\alpha,\alpha}(f^\uparrow).
\]
Replacing $f$ by $f^\uparrow$ strictly lowers $F$ whenever $f$ depends on $B$.

Rearrange a minimizing sequence. The bound $F(f)\ge c(1-\alpha)\Var f$ and shifts by the common period give bounded second moments. Monotonicity and the Gaussian tails then bound values on compact intervals. Diagonal extraction on the rationals gives convergence at all continuity points of a monotone limit. Fatou's lemma controls the second moment and squared alignment cost. Bounded convergence gives convergence of characteristic functions. Thus the limit attains the minimum. The Gaussian witness in \prooflink{app:replacement} excludes constants. Finally $\Pr(B'>0\mid B=b)=\Phi(\beta b/\sqrt{1-\beta^2})>1/2$ for $b>0$, with the reverse inequality for $b<0$.
\end{proof}
\section{Proofs for the nonlinear update}\label{app:dyn}
\subsection{The contraction estimate}
\begin{proof}[Proof of Theorem~\ref{th:collapse}]
With $z=z_w(x)$ define
\[
 e=az+bz^3-z_v(x)/2,\qquad D=(a+3bz^2)(1-z^2).
\]
Conditioning on the sign flip gives $2\mathcal L=\E e^2+3V(v)/4$. Differentiation under the integral is justified by continuity of the derivatives on compact parameter boxes and $[-1,1]$. The student increments are $-\E(eDx,ez,ez^3)/4$. Zero residual with $v=w$ gives the two fixed families.

Work in the larger box $m\le.01$, $.75\le a\le1.25$, $|b|\le1$. Write $z=c_w wx$ with $.9999\le c_w\le1$ by the derivative bound for $\tanh$ on this interval, using $c_w=1$ at zero. Put $A=c_w(a+bz^2)$. Both $A$ and $D$ lie in $[.74,1.26]$. Before averaging, the student update is
\[
 (1-DAx^2/4)w+(D c_v x^2/8)v.
\]
Both coefficients are nonnegative. Their sum is at most $1-.0444 x^2$, since $.74(.74-.5)/4=.0444$. As $\E X^2=1/3$, $|w^+|\le.9852 m$ and $m^+\le.999m$. Also $|e|\le1.76m|x|$ gives
\[
 |a^+-a|,\ |b^+-b|\le .15 m^2.
\]
The total drift in either head coefficient is at most $.15(.01)^2/(1-.999^2)<.008$. Induction from the smaller initial box therefore justifies every use of the estimates. The uniform bound and the loss limit follow. Positive $w$ with nonnegative $v$ gives $w^+\ge w/2$ and preserves positivity, so every finite student map from the stated seed is injective.

For the seed $w_0=v_0=1/200$, initially $|e|\ge|z|/2$ and $\mathcal L_0\ge(.9999/200)^2/6$. After one update,
\[
 w_0/2\le w_1\le .9852w_0,\quad w_1\le v_1\le w_0,\quad
 |a_1-1|\le.0001,\quad |b_1|\le1 .
\]
Substitution in $e=(Aw_1-c_{v_1}v_1/2)x$ gives $|e|\le .496w_0|x|$ and hence $\mathcal L_1\le(.496^2+.75)w_0^2/6<\mathcal L_0$.

For $L|w|\le1/2$, average the losses at $x$ and $-x$. The even part of a decoder adds a nonnegative square. The absolute odd part is at most $L|z_w(x)|\le|x|/2$, while the optimal unconstrained prediction is $x/2$. Thus $L z_{|w|}(x)$ attains the best risk, strictly decreasing in $|w|$ on this interval when $L>0$. Apply this with $L\le100$ to the first step.
\end{proof}

\subsection{Variance and one fixed-target step}
\begin{proof}[Proof of Proposition~\ref{prop:anchor}]
The derivative of the variance penalty vanishes at zero. At positive $w$ in the larger box with $0\le v\le w$, the extra term in the unaveraged update is
$2(1/4-V(w))c_w(1-z^2)wx^2$.
Using $V(w)\le .0001$ and $A,D\le1.26$, this outweighs the possible decrease $DAwx^2/4$ by at least $.09wx^2$. Thus $w^+\ge1.03w$, $0\le v^+\le w^+$, and the head drift bound is unchanged. While $w\le.01$ for the first 24 updates, the drift is at most $24(.15)(.01)^2$. Since $(1.03)^{24}/200>.01$, exit occurs by step 24.

For the fixed target,
\[
 \mathcal R'(w)=\E[(2z_w(X)-X)(1-z_w(X)^2)X].
\]
This is $-1/3$ at zero and belongs to $[-.36,-.30]$ for $|w|\le.01$. Consequently the new student weight $u=w^+$ obeys
\[
 -.009852+.075\ell\le u\le.009852+.09\ell,
 \qquad 1/40\le u\le.3,\qquad u\le.11\ell .
\]
The teacher satisfies $|v^+|\le u/2$. The head drift estimate still applies because the new term depends only on $w$. Hence $|e^+|\le1.65u|x|$ and $\mathcal L^+\le u^2/2$ using the conditional loss formula.

The preceding optimal-readout calculation gives $R_1(w)=\mathcal R(|w|)$ and $R_1(u)=\mathcal R(u)$. For $0\le t\le.3$, $.91t|x|\le|z_t(x)|\le t|x|$, so
\[
 \mathcal R(|w|)-\mathcal R(u)\ \ge\ ((.91-u)u-.01)/3\ \ge\ u/10 .
\]
For the last inequality, the concave quadratic $(.61-u)u$ exceeds $.01$ at both endpoints $1/40,.3$. Since $\mathcal R(w)\ge R_1(w)$, the augmented loss decreases by at least $\ell u/10-u^2/2\ge\ell u/25\ge1/2000$. The risk gain is at least $1/400$. Finally, evaluating $2^{-n}z$ at horizon $n+1$ contributes $4^{-n}\E(z^2-Xz)$ in addition to the unchanged second moment of $X_{n+1}$. Subtraction proves the horizon claim.
\end{proof}
\Needspace{.8\textheight}
\section{Scope of machine verification}\label{app:formal}
The proofs in the text are self-contained apart from the cited mathematical results. The accompanying Lean~4 development separates statements about finite scoring rules from the analytic models used to interpret them. The entries below specify which hypotheses are passed to the formal arguments.

\begin{center}
\small
\begin{tabular}{@{}p{.29\linewidth}p{.67\linewidth}@{}}
\toprule
Result & What is checked in Lean~4\\
\midrule
Theorem~\ref{th:main} & Both finite objectives, existence of minimizers, nonconstancy, independence expressed through background dependence, stochastic decisions, the $99/1$ scores and families with gaps approaching one.\\[4pt]
Lemma~\ref{lem:energies}, Proposition~\ref{th:law} & Hilbert-space identities for orthogonal components. The formal law comparison assumes that an equal-law background code is feasible.\\[4pt]
Lemma~\ref{lem:row} & The finite-table change in loss, the finite-sample correction, grid constants, compactness after translation, and a strict improvement over constants.\\[4pt]
Theorem~\ref{th:grid} & Randomized decision upper bound and attaining rule, exact grid at zero and on the entire open white interval, all positive soft levels, all positive budgets and the missing endpoint value $q=1$.\\[4pt]
Theorem~\ref{th:noise}, Corollary~\ref{cor:limits} & Original finite losses, explicit separated paths and limits. For Gaussian noise the proofs use normalized densities and all measurable classifiers, including threshold and separated-code constructions.\\[4pt]
Theorems~\ref{th:front} and~\ref{th:vector} & Four-state optimum and arbitrary finite sign vectors. The checks construct the Walsh basis, prove the risk bound, and exhibit white codes with fitted heads attaining both extrema at one loss.\\[4pt]
Theorems~\ref{th:fixed} and~\ref{th:cue}, Corollary~\ref{cor:cue} & Stochastic matrix and separated sketch, label recovery, loss margin, four-state baseline comparison, two-neighbor identity and normalized diagonal iteration.\\[4pt]
Section~\ref{sec:dyn} & Population derivatives, invariant box, seed trajectory, risk changes, horizon identity, normalized head and guarded paths.\\[4pt]
Theorem~\ref{th:lewm} & Conditional prediction cost, uniform stationarity, action success, arbitrary positive grid size, attainment, strict improvement over constants and every-optimum and excess bounds. Finite histories may depend on the current state and action.\\[4pt]
Theorem~\ref{th:sadl} & Scalar capacities, optimal affine replacement, unrestricted attainment, active penalty, loss of the task at both layers and the balanced-sign variant.\\[4pt]
Proposition~\ref{prop:hard} & From the joint uniform interval law, equality of pushforward measures, exact decoding and $L^2$ convergence. The Gaussian quantile application is in the text.\\[4pt]
Appendix~\ref{app:scope} & Support inversion, randomized decisions, Hilbert-space variance, stability given operator and score differences, and the exact atom under batch normalization.\\
\bottomrule
\end{tabular}
\end{center}

\paragraph{Additional analytic arguments.}
This edition adds continuous attainment, intermediate-noise limits and a Gaussian rearrangement example. Formal checks include the finite grid expansion, coercivity under a cost gap, sorting, pooling tied rows, compact optimization and transfer to a decoder without row information for the white construction. The full weak-convergence argument, passage from oracle scores to noisy Bayes envelopes and Gaussian rearrangement argument remain analytic proofs.
The formal results concern the mathematical objectives as defined. They make no assertion about numerical implementations, stochastic optimization or the prevalence of these examples in video.

\begingroup
\small
\begin{thebibliography}{18}\setlength{\itemsep}{1pt}\setlength{\parskip}{0pt}
\bibitem{le} R. Balestriero and Y. LeCun.
LeJEPA: Provable and Scalable Self-Supervised Learning Without the Heuristics.
\arx{2511.08544v3}, 2025. Algorithms 1--2.
\bibitem{code} LeJEPA contributors.
\href{https://github.com/galilai-group/lejepa/blob/main/MINIMAL.md}{Official LeJEPA minimal implementation}. Projection MLP, SIGReg grid and backbone probe. Accessed 16 December 2026.
\bibitem{sfa} H. Sprekeler, T. Zito and L. Wiskott.
\href{https://jmlr.org/papers/volume15/sprekeler14a/sprekeler14a.pdf}{An Extension of Slow Feature Analysis for Nonlinear Blind Source Separation}. JMLR 15, 921--947, 2014.
\bibitem{slow} V. Sobal, Jyothir S V, S. Jalagam, N. Carion, K. Cho and Y. LeCun.
Joint Embedding Predictive Architectures Focus on Slow Features. \arx{2211.10831}, 2022.
\bibitem{platonic} R. Balestriero and Y. LeCun.
Proving and Improving the Platonic Representation Hypothesis with JEPAs. \arx{2610.39302}, 2026.
\bibitem{which} A. Luthra, L. Bryant, T. Zhu and T. Galanti.
Which Tasks Survive Self-Supervised Learning? \arx{2609.38393}, 2026.
\bibitem{world} D. Klindt, Y. LeCun and R. Balestriero.
When Does LeJEPA Learn a World Model? \arx{2605.26379v2}, 2026.
\bibitem{geometry} L. Nicollier, E. Meinhardt-Llopis, M. Pic, P. Mus\'e and G. Facciolo.
Beyond Gaussian Worlds: Latent Geometry Matters for JEPAs. \arx{2609.21656}, 2026.
\bibitem{robinson} J. Robinson, L. Sun, K. Yu, K. Batmanghelich, S. Jegelka and S. Sra.
Can contrastive learning avoid shortcut solutions? \arx{2106.11230}, 2021.
\bibitem{inverse} L. F. Toso, Y. LeCun, J. Anderson and O. Bounou.
Preserving Unstable Modes Through Inverse Dynamics in JEPA World Models. \arx{2610.07540}, 2026.
\bibitem{xu} A. Xu. Good Views Are Not Enough: Global Counterexamples for Gaussian-Regularized JEPAs. \arx{2611.12137}, 2026.
\bibitem{zhao} R. Zhao, Y. Chen, J. Zhang, Z. Zou and T. Che.
Shared Gaussianization: What Gaussian Regularizers Certify About Contrastive Learning, and What They Miss. \arx{2610.10299}, 2026.
\bibitem{das} R. Das and P. Chaudhari. LeJEPA Features Are Not Isotropic, and Should Not Be. \arx{2611.31216}, 2026.
\bibitem{goldfeld} Z. Goldfeld, E. van den Berg, K. Greenewald, I. Melnyk, N. Nguyen, B. Kingsbury and Y. Polyanskiy. Estimating Information Flow in Deep Neural Networks. \href{https://proceedings.mlr.press/v97/goldfeld19a.html}{ICML, 2019}.
\bibitem{pam} G. V. Milovanovi\'c and Z. H. Peri\'c.
\href{https://doi.org/10.1109/TELSKS.1999.804741}{Simple optimization method of one-dimensional M-PAM constellations for the AWGN channels}. TELSIKS, 1999.
\bibitem{lewm} L. Maes, Q. Le Lidec, D. Scieur, Y. LeCun and R. Balestriero.
LeWorldModel: Stable End-to-End Joint-Embedding Predictive Architecture from Pixels. \arx{2603.19312}, 2026.
\bibitem{sadl} J. Sun, Y. Feng, M. Liu, H. Xu, L. Ye, Z. Han, H. Bai, Y. Zhang, H. Zhao and G. Zhang.
SADL: On the Demand-Supply Geometry of Representation Collapse. \arx{2611.21596}, 2026.
\bibitem{borell} E. Mossel and J. Neeman. Robust Optimality of Gaussian Noise Stability. \arx{1210.4126}, 2012. Theorem 1.1.
\end{thebibliography}
\endgroup
\end{document}